%% file: main.tex
\documentclass{article}

\usepackage{microtype}
\usepackage{graphicx}
\usepackage{subcaption}
\usepackage{booktabs} 

\let\ICMLAppendixAddContentsLine\addcontentsline

\usepackage[preprint]{icml2027}

\usepackage{amsmath}
\usepackage{amssymb}
\usepackage{mathtools}
\usepackage{amsthm}
\usepackage{titletoc}
\usepackage{hyperref}
\usepackage{pifont}
\usepackage{titletoc}
\usepackage{multirow}
\usepackage{booktabs,tabularx}

\usepackage[capitalize,noabbrev]{cleveref}

\theoremstyle{plain}

\theoremstyle{definition}

\theoremstyle{remark}

\usepackage[textsize=tiny]{todonotes}

\icmltitlerunning{PhysHear: Learning Embodied Spatial Hearing in Physically Faithful Acoustic Worlds}

\begin{document}

\twocolumn[
    \icmltitle{Learning Embodied Spatial Hearing in Physically Faithful Acoustic Worlds}



  \begin{icmlauthorlist}
    \icmlauthor{Zhiqi Ai}{shu}
    \icmlauthor{Han Cheng}{shu}
    \icmlauthor{Xi Xuan}{uiuc,uef}
    \icmlauthor{Shiyi Mu}{shu}
    \icmlauthor{Jun Jiang}{xjtlu}
    \icmlauthor{Xu Shen}{wu}
    \icmlauthor{Yongjin Zhou}{shu}
    \icmlauthor{Shugong Xu}{xjtlu}
  \end{icmlauthorlist}
  \icmlaffiliation{shu}{Shanghai University, China}
  \icmlaffiliation{xjtlu}{Xi'an Jiaotong-Liverpool University, China}
  \icmlaffiliation{uiuc}{University of Illinois Urbana-Champaign, USA}
  \icmlaffiliation{uef}{University of Eastern Finland, Finland}
  \icmlaffiliation{wu}{Waseda University, Japan}
  \icmlcorrespondingauthor{Shugong Xu, yongjin zhou}{shugong.xu@xjtlu.edu.cn, yjzhou@shu.edu.cn}

  \icmlkeywords{Machine Learning, ICML}

  \vskip 0.3in
]



\printAffiliationsAndNotice{}  
\input{sec/0_abstract}
\input{sec/1_introduction}
\input{sec/2_related}

\input{sec/3_method}
\input{sec/4_experiment}
\input{sec/5_conclusion}

\newpage
\section*{AI Use Statement}

We used ChatGPT to assist with drafting, translation,
language editing, and figure preparation. The authors
reviewed and verified the AI-assisted content and take
full responsibility for the final manuscript.

\section*{Impact Statement}

PhysHear makes high-fidelity hybrid acoustic simulation
practical at scale, enabling embodied agents to learn spatial
hearing in diverse indoor environments. By capturing how sound
propagates around obstacles and between rooms, such simulation
could help future agents use auditory cues to guide exploration,
navigation, and interaction beyond their visual range.
Training in simulation may also reduce the need for large-scale
audio--visual recordings in private spaces.


\bibliography{example_paper}
\bibliographystyle{icml2027}

\newpage
\appendix
\onecolumn
\input{sec/appendix}


\end{document}

%% file: sec/0_abstract.tex
\begin{abstract}

Spatial hearing enables embodied agents to recognize what is sounding, localize where sounds come from, and associate sources across viewpoints. However, acquiring realistic, spatially synchronized audio--visual data at scale remains challenging. Real-world collection is costly, while acoustic simulators face a fidelity--speed trade-off: geometric methods neglect low-frequency wave physics, whereas hybrid wave--geometric solvers are prohibitively slow for large-scale generation.
In this paper, we introduce \textbf{PhysHear}, centered on \textbf{PhysHear-Sim}, a hybrid acoustic simulator that accelerates wave simulation via spatial-basis propagation and doorway coupling, integrating with Isaac Sim to generate synchronized audio, visual, and pose data. Building on this, \textbf{PhysHear-Bench} spans two tracks: multi-source perception with paired FOA audio and $360^\circ$ views, and multi-speaker perception. We further introduce \textbf{PhysHear-Omni}, which augments an omni-modal backbone with an FOA encoder and audio-visual alignment on synthetic data. Experiments show that existing models still struggle with spatial grounding and relational reasoning, whereas PhysHear-Omni improves performance on both tracks. The project page and code are available at \url{https://physhear.github.io}.

    
\end{abstract}

%% file: sec/1_introduction.tex
\section{Introduction}
\label{sec:intro}

Spatial hearing enables embodied agents to determine what sounds
are present and where each comes from~\cite{chen2021semantic}.
Visual context helps agents relate these sounds to objects in
their surroundings~\cite{liu2026jaeger,kim2026hlr}.
Training and evaluation require spatial audio and visual observations
aligned with the agent's pose, along with annotations of each
source's identity and location~\cite{donley2021easycom,chen2024realacousticfields}.
Collecting such data at scale across diverse indoor environments
is costly~\cite{shimada2023starss23,yeow2025environmental}.

Recent benchmarks show that models still struggle to associate
concurrent sounds with their locations~\cite{wen2026mesh,he2026bisa}
and to reason about spatial relations between sound sources and
visible objects~\cite{kim2026hlr,chen2026savu}.
Both abilities depend on spatial cues shaped by how sound
propagates through a scene~\cite{luo2022learning}.
To synthesize these cues at scale, recent work on spatial
audio--language models often uses geometric
acoustics~\cite{chen2022soundspaces,zhu2026spatialomni,liu2026jaeger}
or, in some settings, direct-path rendering alone~\cite{liu2026omniecho}.

These choices reflect a trade-off between acoustic fidelity and
rendering speed. Geometric methods are fast but can miss
low-frequency wave effects such as diffraction and
interference~\cite{savioja2015overview,mehra2015wave}.
Hybrid wave--geometric solvers capture these effects~\cite{wittebol2024hybrid}
but can be prohibitively slow for dense spatial sampling in
indoor environments~\cite{raghuvanshi2010precomputed,tang2022gwa,borrel2024propagation}.

In this work, We introduce \textbf{PhysHear}, a framework for learning and
evaluating embodied spatial hearing. Its hybrid wave--geometric
simulator, \textbf{PhysHear-Sim}, combines spatial-basis acoustic
propagation (SBAP) with doorway coupling to accelerate low-frequency
wave simulation. By reusing a precomputed basis for each room's
wave field, PhysHear-Sim enables dense sampling of source and
receiver positions in multi-room environments.
Integrated with Isaac Sim, it generates first-order Ambisonics
(FOA) audio and $360^\circ$ panoramas in a shared egocentric frame
and synchronizes both with the robot's pose. We use data from PhysHear-Sim to build \textbf{PhysHear-Bench}
and train \textbf{PhysHear-Omni}. The environmental sound
benchmark evaluates multi-source perception, target-source
perception, and spatial reasoning, while the speech benchmark
focuses on multi-speaker and target-speaker perception.
PhysHear-Omni extends Qwen2.5-Omni~\cite{xu2025qwen25omni} with
an FOA encoder and learns to align spatial audio with visual
observations. Experiments show that existing multimodal models
still struggle with spatial perception and relational reasoning
in complex acoustic scenes. PhysHear-Omni substantially improves
both multi-source and multi-speaker perception, along with
spatial reasoning. Our main contributions are summarized as follows:
\begin{itemize}
    \item We develop \textbf{PhysHear-Sim}, a hybrid wave--geometric
    acoustic simulator that combines SBAP with doorway coupling
    to enable dense sampling of source and receiver positions in
    multi-room environments. Integrated with Isaac Sim, it generates
    spatially aligned FOA audio and $360^\circ$ panoramas synchronized
    with robot poses.

    \item We introduce \textbf{PhysHear-Bench}, a pair of complementary
    benchmarks built with PhysHear-Sim. They cover multi-source
    perception, target-source perception, and spatial reasoning
    for environmental sounds, as well as multi-speaker and
    target-speaker perception for speech.

    \item We present \textbf{PhysHear-Omni}, which extends Qwen2.5-Omni
    with an FOA encoder and interleaves temporally aligned spatial
    and semantic audio tokens. Trained on data from PhysHear-Sim,
    it improves multi-source perception, multi-speaker perception,
    and spatial reasoning.
\end{itemize}

%% file: sec/2_related.tex
\section{Related work}

\paragraph{Acoustic Simulation for Embodied Agents}
Acoustic simulators commonly use image sources and ray tracing
to efficiently model sound propagation in indoor
environments~\cite{scheibler2018pyroomacoustics,steamAudio,
lan2024acoustix}.
Embodied simulators such as Sonicverse~\cite{gao2023sonicverse},
SoundSpaces 2.0~\cite{chen2022soundspaces}, and
SonicSim~\cite{li2025sonicsim} integrate geometric acoustics
with visual rendering in shared 3D environments.
As shown in Table~\ref{tab:acoustic_platforms}, these platforms
can be used to generate FOA audio and $360^\circ$ RGB panoramas.
Despite their efficiency, geometric methods can miss
low-frequency wave effects such as room
modes~\cite{savioja2015overview,chen2022soundspaces}.To capture these modes, hybrid approaches such as the GWA
pipeline~\cite{tang2022gwa} and Treble~\cite{treble} combine
low-frequency wave simulation with high-frequency geometric
acoustics.
For a fixed source, a single wave simulation can yield responses
at many receiver locations~\cite{raghuvanshi2010precomputed}.
Dense sampling of source positions, however, can be costly when
the wave field is computed separately for each
position~\cite{borrel2024propagation}.
\textbf{PhysHear-Sim} reduces this cost through SBAP, which
reuses a precomputed spatial basis across source positions
within each room. Doorway coupling extends this reuse to
multi-room environments.

\begin{table}[t]
\centering
\caption{Comparison of acoustic simulators and embodied
audio--visual simulation platforms.}
\label{tab:acoustic_platforms}
\begingroup
\scriptsize
\newcommand{\phyes}{\textcolor[HTML]{08702B}{$\checkmark$}}
\setlength{\tabcolsep}{1.3pt}
\renewcommand{\arraystretch}{1.12}
\resizebox{\columnwidth}{!}{%
\begin{tabular}{@{}lccccc@{}}
\toprule
 & \multicolumn{2}{c}{\textbf{Acoustics}}
 & \multicolumn{2}{c}{\textbf{Outputs}} & \\
\cmidrule(lr){2-3}\cmidrule(lr){4-5}
\textbf{System} & Wave & Geom. & FOA & Pano. & \textbf{Platform}\\
\midrule
\multicolumn{6}{@{}l}{\textit{Acoustic simulation and rendering}}\\
Pyroomacoustics~\cite{scheibler2018pyroomacoustics}
 & - & ISM+RT & - & - & - \\
Steam Audio~\cite{steamAudio}
 & - & RT & \phyes & - & - \\
AcoustiX~\cite{lan2024acoustix}
 & - & RT & - & - & - \\
GWA pipeline~\cite{tang2022gwa}
 & FDTD & RT & - & - & - \\
Treble~\cite{treble}
 & DG & ISM+RT & \phyes & - & - \\
\midrule
\multicolumn{6}{@{}l}{\textit{Embodied audio--visual simulation}}\\
Sonicverse~\cite{gao2023sonicverse}
 & - & RT & \phyes & \phyes & iGibson 2.0 \\
SoundSpaces 2.0~\cite{chen2022soundspaces}
 & - & BiPT & \phyes & \phyes & Habitat-Sim \\
SonicSim~\cite{li2025sonicsim}
 & - & BiPT & \phyes & \phyes & Habitat-Sim \\
\textbf{PhysHear-Sim}
 & DG\,(SBAP) & ISM+RT & \phyes & \phyes & Isaac Sim \\
\bottomrule
\end{tabular}%
}
\par\smallskip
\raggedright
ISM, RT, and BiPT denote the image source method, ray tracing,
and bidirectional path tracing, respectively.
Pano. denotes panoramic RGB images.
Dashes indicate unreported features.
\par\endgroup
\end{table}

%


\paragraph{Benchmarks for Embodied Spatial Hearing}
Audio--visual benchmarks use objects in the scene as spatial
references for locating sound sources. Under a limited field
of view, these tasks include reasoning about occluded and
off-screen sources~\cite{kim2026hlr,chen2026savu}.
Panoramic benchmarks pair $360^\circ$ images with binaural
audio~\cite{ryu2026hearyouare} or panoramic video with FOA
audio~\cite{zeng2026stomniqa}. In multi-speaker settings, benchmarks also assess whether
models can use spatial cues to transcribe a target speaker
amid overlapping voices~\cite{wen2026mesh,he2026bisa}.
\textbf{PhysHear-Bench} comprises two complementary benchmarks
for environmental sounds and speech, both built on PhysHear-Sim's
hybrid wave--geometric simulation
(Table~\ref{tab:spatial_hearing_benchmarks}).

\begin{table}[t]
\centering
\caption{Comparison of spatial hearing benchmarks.}
\label{tab:spatial_hearing_benchmarks}
\scriptsize
\newcommand{\phyes}{\textcolor[HTML]{08702B}{$\checkmark$}}
\newcommand{\phno}{\textcolor[HTML]{851C26}{$\times$}}
\setlength{\tabcolsep}{1.6pt}
\renewcommand{\arraystretch}{1.10}
\resizebox{\columnwidth}{!}{%
\begin{tabular}{@{}lcccccccc@{}}
\toprule
 & \multicolumn{2}{c}{\textbf{Input}}
 & \multicolumn{2}{c}{\textbf{Sound events}}
 & \multicolumn{2}{c}{\textbf{Speech}}
 & \textbf{Spatial} & \textbf{Hybrid} \\
\cmidrule(lr){2-3}\cmidrule(lr){4-5}\cmidrule(lr){6-7}
\textbf{Benchmark} & Audio & Vision & Multi & Target
 & Multi & Target & \textbf{reasoning} & \textbf{sim.} \\
\midrule
SpatialSoundQA~\cite{zheng2024bat}
 & Binaural & -
 & \phno & \phyes & - & - & \phyes & \phno \\
BiCP-Bench~\cite{he2026bisa}
 & Binaural & -
 & - & - & \phyes & \phyes & \phno & - \\
MESH~\cite{wen2026mesh}
 & FOA & -
 & - & - & \phyes & \phyes & \phno & \phno \\
\addlinespace[1.8pt]
HLR-AVSceneQA~\cite{kim2026hlr}
 & Binaural & FoV
 & \phyes & \phyes & \phno & \phno & \phyes & \phno \\
SpatialSceneQA~\cite{liu2026jaeger}
 & FOA & FoV
 & - & - & \phno & \phyes & \phno & \phno \\
SAVU-Bench~\cite{chen2026savu}
 & FOA & FoV
 & \phno & \phyes & - & - & \phyes & - \\
OmniEchoBench-QA~\cite{liu2026omniecho}
 & FOA & FoV
 & \phno & \phyes & - & - & \phyes & - \\
\addlinespace[1.8pt]
Hear You Are~\cite{ryu2026hearyouare}
 & Binaural & $360^\circ$
 & \phno & \phno & - & - & \phyes & \phno \\
ST-OmniQA~\cite{zeng2026stomniqa}
 & FOA & $360^\circ$
 & \phno & \phyes & - & - & \phyes & \phno \\
\midrule
\textbf{PhysHear-Bench}
 & FOA & $360^\circ$
 & \phyes & \phyes & \phyes & \phyes & \phyes & \phyes \\
\bottomrule
\end{tabular}%
}
\end{table}

\paragraph{Multimodal Language Models for Spatial Hearing}
Audio--language models use binaural cues for sound localization
and spatial reasoning~\cite{zheng2024bat,biswas2026owl}.
SPUR and Spatial-Omni extend pretrained models with dedicated
FOA encoders~\cite{sakshi2025spur,zhu2026spatialomni}.
To link sound content with location, MiDashengLM-Spatial uses
intermediate semantic features to guide spatial encoding~\cite{hu2026midashengspatial}.
SAIL~\cite{luo2026sail} groups acoustic and spatial queries by
source, while SpheraAudio and OmniEcho interleave time-aligned
audio and spatial tokens~\cite{you2026spheraaudio,liu2026omniecho}. In embodied settings, models combine these semantic and spatial
cues with visual observations to locate sound-emitting
objects~\cite{liu2026jaeger,kim2026hlr} and reason about source
motion in panoramic video~\cite{zeng2026stomniqa}.
When voices overlap, models can also use direction to select
whose speech to transcribe~\cite{kumar2026sealm,he2026bisa}.
\textbf{PhysHear-Omni} adapts Qwen2.5-Omni~\cite{xu2025qwen25omni}
for multi-source and multi-speaker perception using data
generated by PhysHear-Sim.

%% file: sec/3_method.tex
\section{\textsc{PhysHear-Sim}}
\label{sec:physhear_sim}

PhysHear-Sim integrates a hybrid wave--geometric solver with
Isaac Sim to generate synchronized first-order Ambisonics (FOA)
audio, $360^\circ$ RGB panoramas, and robot poses
(Fig.~\ref{fig:physhear_sim}). Spatial-basis reuse and doorway
coupling accelerate low-frequency wave simulation for dense
spatial sampling. We align sound and vision by anchoring each
sound event to an object in the shared 3D scene.

\subsection{Efficient Hybrid Acoustic Simulation}
\label{sec:physhear_wave}

\paragraph{Hybrid wave--geometric solver.}
We combine low-frequency wave simulation with high-frequency
geometric acoustics~\cite{wittebol2024hybrid}. The wave branch
uses a degree-four discontinuous Galerkin (P4-DG)
method~\cite{melander2024dg} on a tetrahedral mesh with
frequency-dependent boundary admittance. The geometric branch
uses the image-source method (ISM)~\cite{allen1979image} for
direct sound and specular reflections up to fourth order.
Ray tracing (RT) from the receiver accounts for scattering
and higher-order reflections. (Appendix~\ref{sec:supp_hybrid_solver}).

\begin{figure}[t]
    \centering
    \includegraphics[width=\linewidth]{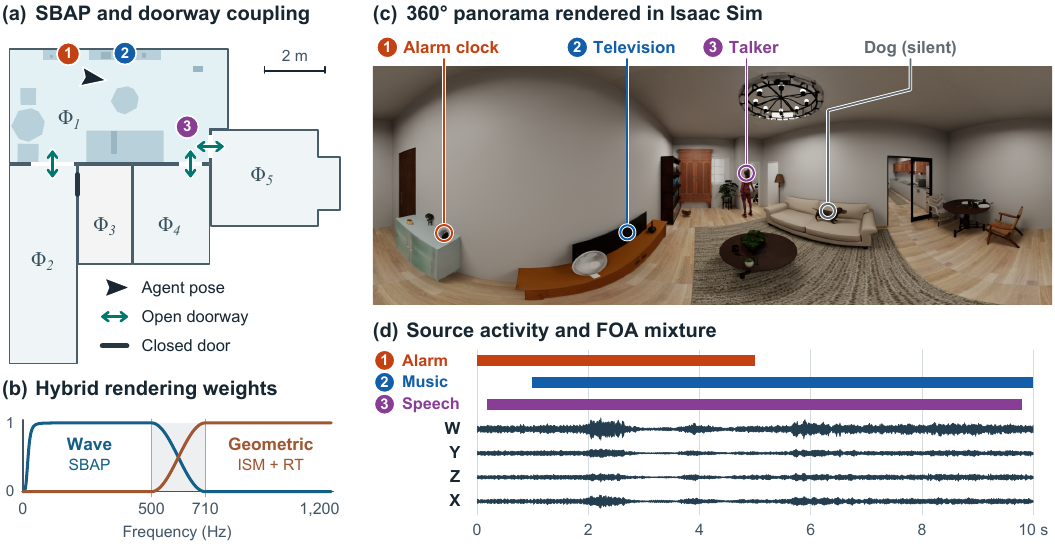}
    \caption{\textbf{Overview of PhysHear-Sim.}
    (a) Spatial-basis acoustic propagation (SBAP) reuses room-specific
    bases $\Phi_i$ and couples adjacent rooms through doorways.
    (b) Wave and geometric responses are blended over 500--710\,Hz.
    (c) A $360^\circ$ RGB panorama rendered in Isaac Sim, with sound
    events anchored to their corresponding objects.
    (d) Source activity and the resulting FOA audio.}
    \label{fig:physhear_sim}
\end{figure}

For each FOA channel, we combine the wave and geometric
transfer functions $H_{\mathrm{LF}}$ and $H_{\mathrm{GA}}$ as
\begin{equation}
\begin{aligned}
 H_{\mathrm{hyb}}(f)
  ={}& w(f)B_{20}(f)H_{\mathrm{LF}}(f)\\
     &+[1-w(f)]H_{\mathrm{GA}}(f),
\end{aligned}
\label{eq:PhysHear_hybrid}
\end{equation}
where $B_{20}(f)$ is a zero-phase 20\,Hz high-pass correction.
The raised-cosine weight $w(f)$ decreases from one to zero
between 500 and 710\,Hz (Fig.~\ref{fig:physhear_sim}b).
An inverse Fourier transform yields the broadband FOA room
impulse response (RIR).

\paragraph{Spatial-basis acoustic propagation (SBAP).}
For a given source, one forward DG simulation yields the
low-frequency response $H_{\mathrm{LF}}$ at many receivers.
Sampling both source and receiver positions densely, however,
requires many such full-order simulations. To reduce this cost,
SBAP approximates the wave fields generated by different sources
using a common set of precomputed spatial basis functions.

We construct a pressure basis using the Rayleigh--Ritz method
and derive a compatible basis for particle velocity from its
gradients. Projecting the P4-DG equations onto these bases and
eliminating the velocity coefficients yields the reduced
transfer function from volume velocity at the source
$\mathbf x_s$ to pressure at the receiver $\mathbf x_r$,
\begin{equation}
 T_{rs}(s)=\rho_0 c^2\,\Phi(\mathbf x_r)^\top
 A(s)^{-1}\Phi(\mathbf x_s),
 \label{eq:PhysHear_sbap}
\end{equation}
where $\Phi(\mathbf x)$ is the vector of pressure basis values
at $\mathbf x$ and $A(s)$ is the reduced pressure operator at
Laplace frequency $s$. Here, $\rho_0$ denotes air density and
$c$ the speed of sound. For fixed geometry and materials, only $\Phi(\mathbf x_s)$ and
$\Phi(\mathbf x_r)$ vary across source--receiver pairs.
At each frequency, we therefore reuse $A(s)$ to solve for
multiple sources in a batch. A single matrix multiplication
then evaluates their fields at all sampled receivers. Appendix~\ref{sec:supp_sbap}
derives Eq.~\eqref{eq:PhysHear_sbap} and bounds the error
introduced by spatial projection.

\paragraph{Doorway coupling.}
In a single residence, different combinations of open and
closed doors alter how sound propagates between rooms.
To avoid rebuilding a global basis for each configuration,
we apply SBAP to individual rooms and couple them through
their doorways (Fig.~\ref{fig:physhear_sim}a).
For each room $i$, we use its local basis $\Phi_i$ to precompute
a scattering operator $S_i$ that maps incoming to outgoing
waves.
The incoming wave coefficients $a$ satisfy
\begin{equation}
 (I-J_d S)a=J_d g_s,
 \label{eq:PhysHear_doorway}
\end{equation}
where $S=\operatorname{diag}(S_i)$, $g_s$ is the source term,
and $J_d$ encodes room connectivity for door configuration $d$.
When only connectivity changes, we reuse $\Phi_i$ and $S_i$
and solve the interface system with the updated $J_d$. (Appendix~\ref{sec:supp_door_coupling}).

\subsection{Multimodal Integration with Isaac Sim}
\label{sec:physhear_rendering}

We screened and manually reviewed openly licensed 3D assets
from sources including Objaverse~\cite{deitke2023objaverse}
and Sketchfab~\cite{sketchfab}. Our library contains 2,195
models of potential sound sources and 1,561 silent visual
distractors. We bind each sound event to a specific object
instance in the scene. Our acoustic solver and Isaac Sim~\cite{nvidiaisaacsim} share
an OpenUSD scene~\cite{pixaropenusd}. The transform that places
an object in the visual scene also maps its emission point into
world coordinates for the acoustic solver. We derive the camera
and receiver poses from the same robot pose using their respective
extrinsics. The resulting FOA audio and $360^\circ$ RGB panorama
are aligned in the robot's coordinate frame
(Appendix~\ref{sec:supp_isaac_integration}).

\section{\textsc{PhysHear-Bench}}
\label{sec:physhear_bench}

\begin{figure}[t]
    \centering
    \includegraphics[width=\linewidth]{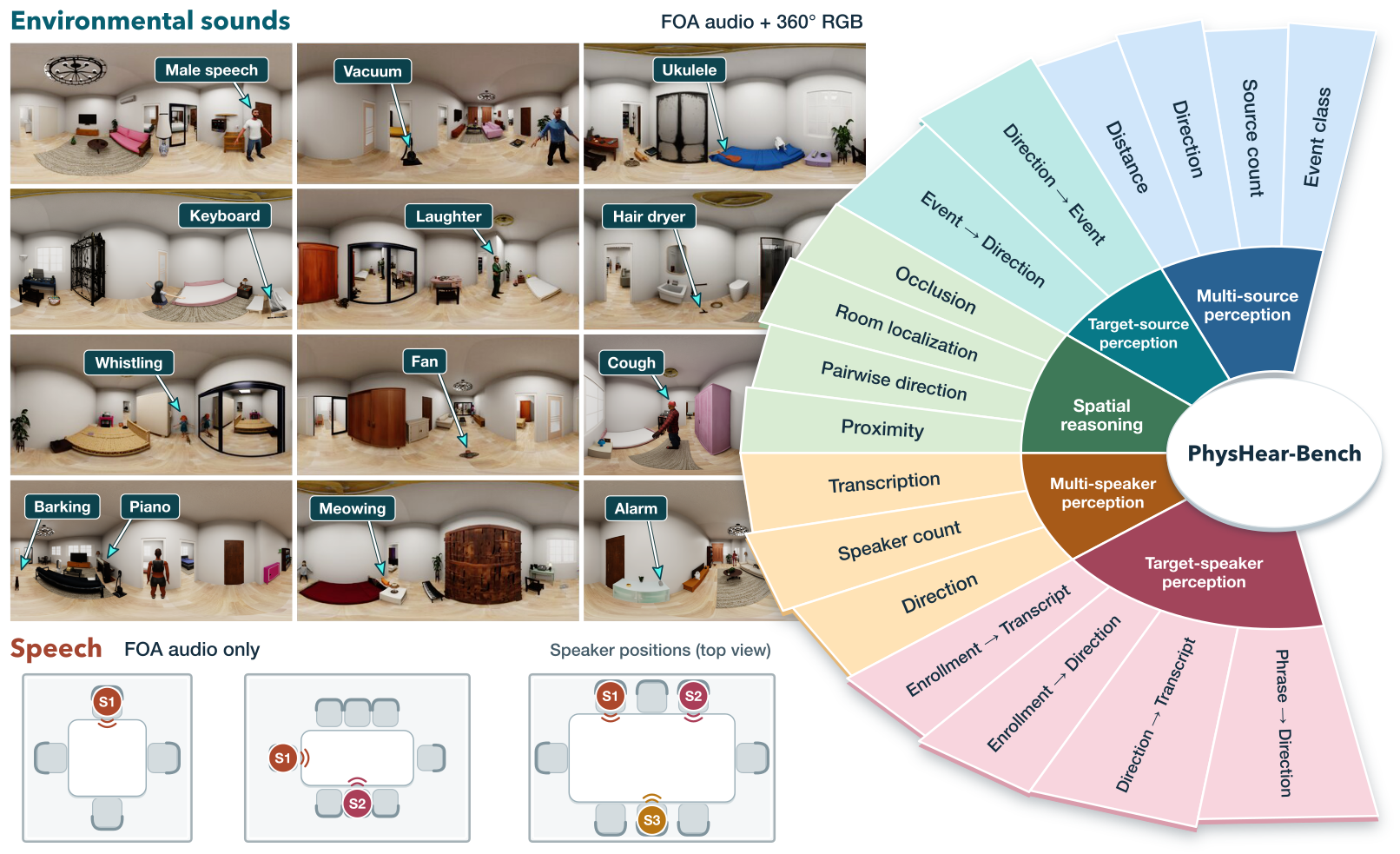}
    \caption{\textbf{Overview of PhysHear-Bench.}
    The multi-source benchmark pairs FOA audio with $360^\circ$
    RGB panoramas, while the multi-speaker benchmark uses FOA
    audio alone. Arrows highlight active sound sources, and
    floor plans illustrate speaker positions.}
    \label{fig:physhear_bench}
\end{figure}

\begin{table}[t]
\centering
\caption{\textbf{QA examples from \mbox{PhysHear-Bench}.}
We shorten the prompts and simplify the answer formats for clarity.}
\label{tab:physhear_qa}
\begingroup
\scriptsize
\setlength{\tabcolsep}{2.5pt}
\renewcommand{\arraystretch}{1.03}
\newcommand{\phQ}{\raggedright\textbf{\textit{Q.}}~}
\newcommand{\phA}{\textbf{\textit{A.}}~}
\newcommand{\phAns}[1]{\enspace\mbox{\phA #1}}
\newcommand{\phGroup}[2]{%
  \smash{\begin{tabular}[t]{@{}l@{}}
    \textbf{#1}\\\textbf{#2}
  \end{tabular}}}
\newlength{\phQALabels}
\settowidth{\phQALabels}{%
  \begin{tabular}{@{}ll@{}}
    \textbf{Target-speaker} & Dir.\,$\to$\,Event\\
    \textbf{Multi-speaker} & Event\,$\to$\,Dir.\\
    \textbf{Task family} & Pairwise dir.\\
    & All speakers\\
    & Enr.\,$\to$\,Transc.\\
    & Dir.\,$\to$\,Transc.\\
    & Phrase\,$\to$\,Dir.
  \end{tabular}}
\providecommand{\toprule}{\noalign{\hrule height .8pt\vskip 3pt}}
\providecommand{\midrule}{\noalign{\vskip 2pt\hrule height .45pt\vskip 3pt}}
\providecommand{\bottomrule}{\noalign{\vskip 2pt\hrule height .8pt}}
\begin{tabular}{@{}llp{\dimexpr\linewidth-\phQALabels-2\tabcolsep\relax}@{}}
\toprule
\textbf{Task family} & \textbf{Subtask} & \textbf{Representative example} \\
\midrule
\phGroup{Multi-source}{perception}
& All sources
& \phQ List all active sound sources. Give the direction and distance of each.\newline
  \phA Ringing phone (left, 2--3\,m)\newline
  \phantom{\phA}Cat (front-left, $<1$\,m)\newline
  \phantom{\phA}Alarm (back, 1--2\,m) \tabularnewline
\midrule
\phGroup{Target-source}{perception}
& Dir.\,$\to$\,Event
& \phQ What do you hear to your front~left?\phAns{A cat.} \tabularnewline[2pt]
& Event\,$\to$\,Dir.
& \phQ Where is the alarm ringing?\phAns{Behind you.} \tabularnewline
\midrule
\phGroup{Spatial}{reasoning}
& Occlusion
& \phQ Does furniture block the direct path from the fan to the robot?\phAns{Yes.} \tabularnewline[2pt]
& Map
& \phQ On the floor plan, which room contains the barking dog?\phAns{Room B.} \tabularnewline[2pt]
& Pairwise dir.
& \phQ If you turn to face the phone, is the cat on your left or right?\phAns{Right.} \tabularnewline[2pt]
& Proximity
& \phQ Which is closer to the ringing phone, the cat or the alarm?\phAns{The cat.} \tabularnewline
\midrule
\phGroup{Multi-speaker}{perception}
& All speakers
& \phQ Transcribe and locate each speaker.\newline
  \phA ``He only shook his head.'' (front-right)\newline
  \phantom{\phA}``Now that too is over.'' (front) \tabularnewline
\midrule
\phGroup{Target-speaker}{perception}
& Enr.\,$\to$\,Transc.
& \phQ What does the enrolled speaker say in the mixture?\phAns{``Marie sighed.''} \tabularnewline[2pt]
& Enr.\,$\to$\,Dir.
& \phQ Where is the enrolled speaker?\phAns{Front-left.} \tabularnewline[2pt]
& Dir.\,$\to$\,Transc.
& \phQ What does the speaker in front of you say?\newline
  \phA ``I am very glad.'' \tabularnewline[2pt]
& Phrase\,$\to$\,Dir.
& \phQ Where is the speaker who says \mbox{``the sea is calm''}?\phAns{Right.} \tabularnewline
\bottomrule
\end{tabular}
\endgroup
\end{table}

PhysHear-Bench evaluates spatial hearing for environmental
sounds in homes and speech in meeting rooms
(Fig.~\ref{fig:physhear_bench}). For both benchmarks, we use
hybrid room impulse responses from PhysHear-Sim to
spatialize each source before mixing the signals into FOA audio.
We derive questions and reference answers for five task families
from source annotations, scene geometry, and agent poses
(Table~\ref{tab:physhear_qa}).

\paragraph{Multi-Source Benchmark}
\label{sec:multi_source}

Each 10-second FOA mixture is paired with a spatially aligned
$360^\circ$ RGB panorama. We convert 540 furnished homes
(2,518 rooms) from HomeWorld~\cite{li2026homeworld} to USD for
use in Isaac Sim. We allocate 500 homes to training, 10 to
development, and 30 to testing. We sample 1-2 receiver positions per selected room and
vary the agent's heading to obtain six base poses per training
or development home and eight per test home. Each pose has 2-3 arrangements of sound sources and silent distractors.
For a given panorama, we mix 1-4 sources with varying
onset times and relative levels. We retain 40 sound classes with matching 3D assets and collect
29,376 recordings (61.3 hours) primarily from
FSD50K~\cite{fonseca2022fsd50k},
AudioSet~\cite{gemmeke2017audioset}, and
WavCaps~\cite{mei2024wavcaps}.
We generate 1,098,000 mixtures totaling about 3,000 hours. (Appendix~\ref{app:homes}).

For multi-source perception (Table~\ref{tab:physhear_qa}), agents
report each active source's event class, direction, and horizontal
distance. Target-source questions ask agents to identify an event
by its direction or locate it by its class. Each cue uniquely
identifies one active source. Spatial reasoning tasks cover relative direction, proximity,
occlusion by furniture, and room localization. To isolate acoustic
cues for room localization, we render the same target recording
in three candidate rooms while keeping all other sources fixed.
Each mixture is presented separately with the same panorama
and labeled floor plan. (Appendix~\ref{app:source_qa}).

\paragraph{Multi-Speaker Benchmark}
\label{sec:multi_speaker}

We use 20 meeting-room layouts from AcousticRooms~\cite{liu2025haae},
with 13 for training, two for development, and five for testing.
Each room has 10 acoustic material configurations, with
23 receiver poses per configuration (5 in test rooms). We assign one to three speakers to distinct seats around a
conference table and use PhysHear-Sim to spatialize
each LibriSpeech~\cite{panayotov2015librispeech} utterance at
the corresponding seat. We then mix the signals following
the LibriSpeechMix~\cite{kanda2020joint}, yielding
541k FOA mixtures (about 3,000 hours).(Appendix~\ref{app:speech_qa})

For multi-speaker perception (Table~\ref{tab:physhear_qa}), agents
transcribe and localize each speaker, even when voices overlap.
Target-speaker questions identify one speaker in a two- or
three-speaker mixture using a direction, a spoken phrase,
or a three-second enrollment clip rendered in a different room.

\begin{figure*}[t]
    \centering
    \includegraphics[width=\linewidth]{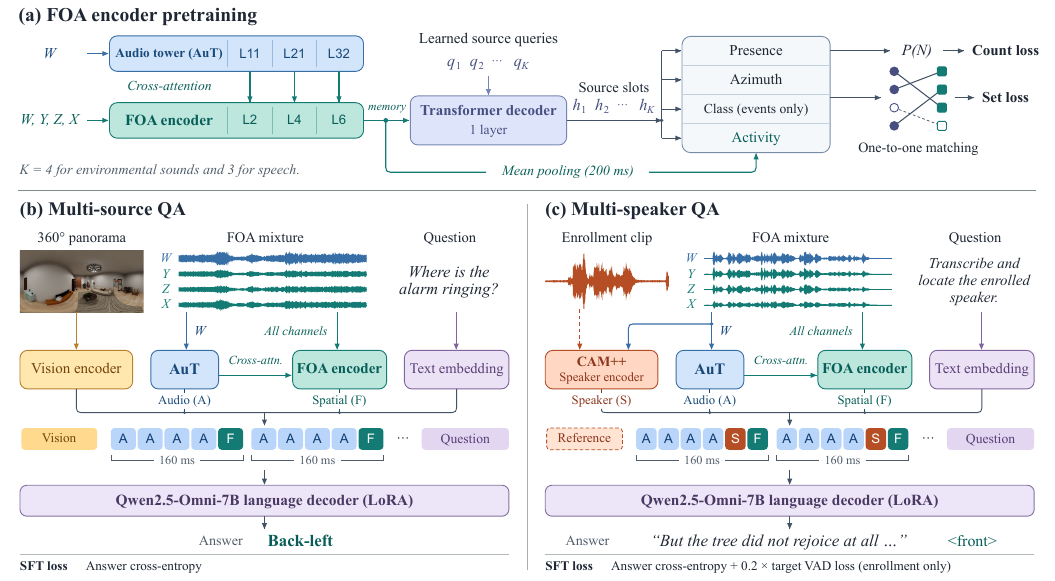}
    \caption{\textbf{Overview of PhysHear-Omni.}
    (a) The FOA encoder integrates multi-layer AuT features
    through cross-attention. During pretraining, a query decoder
    predicts each source's direction and activity.
    Both QA models interleave audio and spatial tokens, incorporating
    (b) panoramic visual tokens for multi-source QA and
    (c) CAM++ speaker tokens for multi-speaker QA.}
    \label{fig:physhear_omni}
\end{figure*}

\section{\textsc{PhysHear-Omni}}
\label{sec:physhear_omni}

PhysHear-Omni extends Qwen2.5-Omni-7B~\cite{xu2025qwen25omni}
with an FOA encoder to associate overlapping sounds with their
directions. We train the multi-source and multi-speaker models
separately, using source annotations from PhysHear-Sim
for spatial pretraining and QA pairs from the training splits
of PhysHear-Bench for fine-tuning.

\subsection{FOA Encoder Pretraining}
\label{sec:physhear_foa}

Qwen2.5-Omni's audio tower (AuT) encodes the omnidirectional
$W$ channel. The FOA encoder takes a seven-channel input
combining four FOA log-mel spectrograms with the normalized
acoustic intensity vector $(I_x,I_y,I_z)$~\cite{politis2020seld}.
At three layers of the FOA encoder, local cross-attention
fuses each spatial frame with a temporally aligned window
of AuT features (Fig.~\ref{fig:physhear_omni}a).

During pretraining, a single-layer Transformer decoder uses
learned queries to predict source presence, azimuth, and
temporal activity, as well as event classes for environmental
sounds. Following DETR~\cite{carion2020detr}, we use minimum-cost
bipartite matching to assign each source to a distinct query
for the entire clip. We also supervise the source count
distribution derived from the predicted presence probabilities.

\subsection{Multimodal Question Answering}
\label{sec:physhear_omni_qa}

After pretraining, we discard the source prediction decoder
and retain the frame-level features from the FOA encoder.
For each 160\,ms interval, we concatenate four consecutive
feature vectors and project them into a single spatial token,
which follows the four audio tokens from AuT.

\paragraph{Multi-source QA.}
To relate sound directions to the scene layout, we align
the FOA mixture and the $360^\circ$ RGB panorama with the
agent's heading. Following the sensor layout of
STARSS23~\cite{shimada2023starss23}, we place the FOA
receiver 1.5\,m above the floor and the camera directly
above it at 1.6\,m. We encode the panorama with Qwen2.5-Omni's
vision encoder and prepend the visual tokens to the
interleaved audio and spatial tokens (Fig.~\ref{fig:physhear_omni}b).
For room localization, we also provide a labeled floor plan.

\paragraph{Multi-speaker QA.}
To associate each utterance with the speaker's identity and
direction, we extract speaker features from the mixture's
$W$ channel using a frozen CAM++ encoder~\cite{wang2023campp}.
We project these features into one speaker token per 160\,ms
interval and insert it immediately before the spatial token
(Fig.~\ref{fig:physhear_omni}c). Given the target speaker's
enrollment utterance, we use the same encoder to extract
reference tokens and prepend them to the sequence.

\subsection{Implementation Details}
\label{sec:physhear_omni_impl}

Before introducing the FOA encoder, we adapt AuT to far-field
audio through supervised fine-tuning (SFT) on the 16\,kHz
$W$ channel. Both models use LoRA~\cite{hu2022lora} ($r=32$,
$\alpha=64$) for AuT and the language decoder. For environmental
sounds, we additionally adapt the vision encoder with LoRA
($r=16$, $\alpha=32$). We then freeze the adapted AuT and use its intermediate
features to pretrain the FOA encoder. The encoder comprises
six Transformer layers with a hidden size of 384 and six
attention heads per layer. We restrict cross-attention to
AuT features within 240\,ms of each spatial frame and
supervise source activity in 200\,ms windows. Finally, we introduce spatial tokens for a second round of
SFT on PhysHear-Bench. We update the spatial projection and
the language decoder's LoRA adapters in both models, as well
as the FOA encoder for multi-source QA. We use AdamW with a
global batch size of 64 and a weight decay of 0.01.
Both models minimize cross-entropy over answer tokens, with
an auxiliary target-speaker activity loss weighted by $0.2$
for enrollment-based questions. Further training details
are provided in Appendix~\ref{app:omni}.

%% file: sec/4_experiment.tex
\section{Experiments}
\label{sec:experiments}

\subsection{Experimental Setup}
\label{sec:experimental_setup}

\paragraph{Baselines.}
On both benchmarks, we evaluate Qwen2.5-Omni~\cite{xu2025qwen25omni},
Spatial-Omni (SO-7B)~\cite{zhu2026spatialomni},
JAEGER~\cite{liu2026jaeger}, and
Qwen3.8-Omni-Flash~\cite{qwen2026qwen38omni} without further
training. For speech transcription, we also include
MT-LLM~\cite{meng2025mtllm} and
Xiaomi-CocktailASR-1~\cite{zhang2026cocktailasr}. Our trained baselines include the first-stage SFT model
(Qwen2.5-Omni-SFT) and the pretrained FOA encoder with its
prediction decoder (FOA Expert). We also evaluate
their cascade, which pairs events or transcripts predicted
by the SFT model with directions estimated by the FOA Expert.

\paragraph{Evaluation Metrics.}
We use eight $45^\circ$ azimuth sectors relative to the agent's
heading and four horizontal distance bins with boundaries at
1, 2, and 3\,m. 
For multi-source perception, we report mean
per-clip multiset F1 for event classes (Class), class--direction
pairs (Dir.), and class--distance pairs (Dist.). For multi-speaker perception, we score localization
independently of transcription. We match predicted and
reference directions one-to-one within each sector and
report the fraction of reference directions matched (Dir.). We report word error rate (WER) for transcription. 

For
all-speaker transcription, we concatenate predictions in
output order and choose the reference speaker order that
minimizes word-level edit distance for each mixture.
Target-speaker WER uses only the target speaker's transcript.
We report accuracy for all remaining tasks.

\begin{figure}[!t]
\centering

\captionsetup{position=above}
\includegraphics[width=\linewidth]{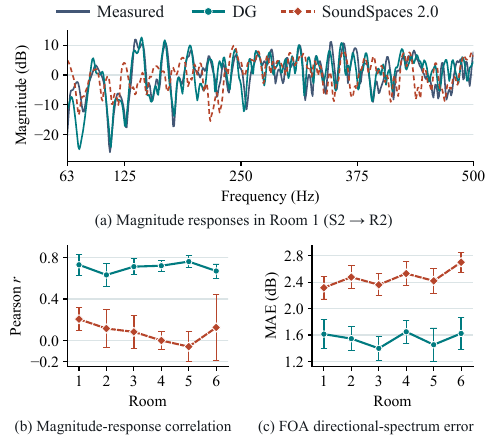}
\caption{\textbf{Low-frequency validation in six ARPEGE rooms.}
(a)~The held-out path in Room~1 with the highest DG correlation
(63--500\,Hz). Over 63--250\,Hz, we report (b)~correlation on
40 held-out paths and (c)~FOA directional-spectrum MAE on all
measured paths. Error bars show $\pm1$ SD within each room.}
\label{fig:arpege_validation}
\par\vspace{\floatsep}

\nextfloat
\captionsetup{position=below}
\includegraphics[width=\linewidth]{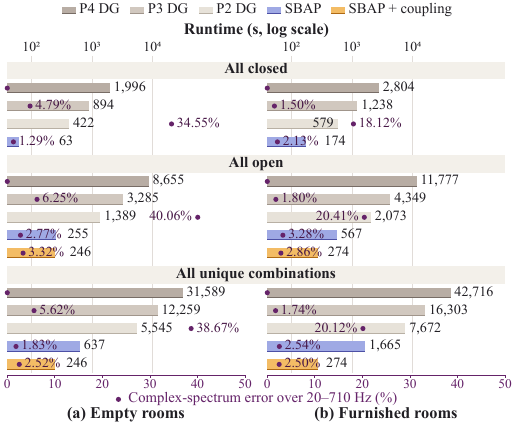}
\caption{\textbf{Runtime and spectral error in a HomeWorld scene.}
Bars show estimated DG runtimes and SBAP precomputation times
for 0.5\,s RIRs. Dots show mean relative complex-spectrum
error against P4 DG.}
\label{fig:sbap_runtime}

\end{figure}

\begin{table*}[!t]
\centering
\caption{\textbf{Multi-source perception, target-source perception,
and spatial reasoning on PhysHear-Bench.}
We report mean per-clip multiset F1 (\%) for Class, Dir., and Dist.
All other tasks use accuracy (\%).}
\label{tab:environmental_sound}

\begingroup
\scriptsize
\setlength{\tabcolsep}{2.5pt}
\renewcommand{\arraystretch}{1.14}
\resizebox{\textwidth}{!}{%
\begin{tabular}{@{}l*{12}{c}@{}}
\toprule
\multirow{2}{*}{\textbf{Model}}
& \multicolumn{2}{c}{\textbf{Input}}
& \multicolumn{4}{c}{\textbf{Multi-Source Perception}}
& \multicolumn{2}{c}{\textbf{Target-Source Perception}}
& \multicolumn{4}{c}{\textbf{Spatial Reasoning}} \\
\cmidrule(lr){2-3}\cmidrule(lr){4-7}
\cmidrule(lr){8-9}\cmidrule(l){10-13}
& Audio & Vision
& Class$\uparrow$ & Count$\uparrow$ & Dir.$\uparrow$ & Dist.$\uparrow$
& Dir.$\to$Event$\uparrow$ & Event$\to$Dir.$\uparrow$
& Occlusion$\uparrow$ & Room Loc.$\uparrow$
& Pairwise Dir.$\uparrow$ & Proximity$\uparrow$ \\
\midrule
Random
& -- & --
& 5.44 & 25.00 & 0.70 & 1.39
& 2.50 & 12.50
& 50.00 & 33.33 & 50.00 & 50.00 \\
\midrule
\multicolumn{13}{@{}l}{\textit{Zero-shot baselines}} \\
\addlinespace[2pt]
Qwen2.5-Omni
& $W$ & $\checkmark$
& 39.90 & 26.10 & -- & 8.36
& -- & --
& -- & -- & -- & -- \\
Spatial-Omni (SO-7B)
& FOA & $\checkmark$
& 12.74 & 24.75 & 3.23 & 2.41
& 8.00 & 18.60
& 39.68 & 32.59 & 56.00 & 51.50 \\
JAEGER
& FOA & $\checkmark$
& 4.67 & 25.60 & 0.52 & 1.12
& 1.00 & 13.60
& 50.00 & 32.96 & 47.40 & 32.30 \\
Qwen3.8-Omni-Flash
& $W$ & $\checkmark$
& 46.06 & 37.05 & -- & 13.58
& -- & --
& -- & -- & -- & -- \\
Qwen3.8-Omni-Flash
& FOA & $\checkmark$
& 45.55 & 36.45 & 10.40 & 14.31
& 26.60 & 19.20
& 50.00 & 32.22 & 47.80 & 53.10 \\
\midrule
\multicolumn{13}{@{}l}{\textit{Models trained on PhysHear-Bench}} \\
\addlinespace[2pt]
FOA Expert
& FOA & --
& 73.04 & 82.88 & 59.60 & --
& 50.45 & 54.78
& -- & -- & -- & -- \\
Qwen2.5-Omni-SFT
& $W$ & $\checkmark$
& 77.02 & 70.87 & -- & 58.79
& -- & --
& -- & -- & -- & -- \\
\quad + FOA Expert (cascade)
& FOA & $\checkmark$
& 77.88 & 82.80 & 61.63 & 57.21
& 60.20 & 61.00
& 50.00 & 34.07 & 72.00 & 60.70 \\
\addlinespace[1pt]
\textbf{PhysHear-Omni}
& FOA & $\checkmark$
& \textbf{83.59} & \textbf{85.50} & \textbf{72.95} & \textbf{66.73}
& \textbf{80.20} & \textbf{81.60}
& \textbf{68.25} & \textbf{66.67} & \textbf{93.40} & \textbf{89.90} \\
\bottomrule
\end{tabular}%
}
\par\smallskip
\begin{minipage}{\textwidth}
\scriptsize
Models use the omnidirectional $W$ channel or all four FOA channels.
$\checkmark$ denotes an aligned $360^\circ$ RGB panorama.
Dashes indicate unused inputs or unreported scores.
\end{minipage}\par
\endgroup

\medskip
\nextfloat 

\caption{\textbf{Multi-speaker and target-speaker perception
on PhysHear-Bench.}
We report WER (\%) for transcription. For multi-speaker perception,
Dir.\ is the percentage of reference directions matched one-to-one.
All other tasks use accuracy (\%).}
\label{tab:spatial_speech}

\begingroup
\scriptsize
\setlength{\tabcolsep}{4pt}
\renewcommand{\arraystretch}{1.14}

\resizebox{0.85\textwidth}{!}{%
\begin{tabular}{@{}l*{8}{c}@{}}
\toprule

\multirow{2}{*}{\textbf{Model}}
& \multirow{2}{*}{\textbf{Audio}}
& \multicolumn{3}{c}{\textbf{Multi-Speaker Perception}}
& \multicolumn{4}{c}{\textbf{Target-Speaker Perception}} \\
\cmidrule(lr){3-5}
\cmidrule(l){6-9}
&
& Transc.$\downarrow$
& Count$\uparrow$
& Dir.$\uparrow$
& Enr.$\to$Transc.$\downarrow$
& Enr.$\to$Dir.$\uparrow$
& Dir.$\to$Transc.$\downarrow$
& Phrase$\to$Dir.$\uparrow$ \\
\midrule

Random
& -- & -- & 33.33 & 12.50
& -- & 12.50 & -- & 12.50 \\

\midrule
\multicolumn{9}{@{}l}{\textit{Off-the-shelf baselines}} \\
\addlinespace[2pt]

MT-LLM
& $W$ & 17.35 & 93.35 & --
& 31.19 & -- & -- & -- \\

Xiaomi-CocktailASR-1
& $W$ & -- & -- & --
& \textbf{10.30} & -- & -- & -- \\

Qwen2.5-Omni
& $W$ & 24.98 & 52.12 & --
& 95.03 & -- & -- & -- \\

Spatial-Omni (SO-7B)
& FOA & 71.56 & 49.66 & 46.06
& 99.10 & 13.30 & 87.84 & 21.76 \\

JAEGER
& FOA & 120.16 & 26.37 & 36.33
& 100.13 & 37.58 & 126.86 & 19.66 \\

Qwen3.8-Omni-Flash
& $W$ & 17.77 & 78.54 & --
& 43.21 & -- & -- & -- \\

Qwen3.8-Omni-Flash
& FOA & 15.80 & 81.45 & 29.16
& 47.20 & 19.13 & 93.30 & 15.46 \\

\midrule
\multicolumn{9}{@{}l}{\textit{Models trained on PhysHear-Bench}} \\
\addlinespace[2pt]

FOA Expert
& FOA & -- & 94.62 & 83.83
& -- & -- & -- & -- \\

Qwen2.5-Omni-SFT
& $W$ & 12.74 & 91.88 & --
& 22.99 & -- & -- & -- \\

\quad + FOA Expert (cascade)
& FOA & 12.74 & 94.62 & 83.83
& 22.99 & 70.29 & 47.22 & 61.41 \\

\addlinespace[1pt]
\textbf{PhysHear-Omni}
& FOA
& \textbf{12.15} & \textbf{97.60} & \textbf{83.97}
& 21.22 & \textbf{81.37}
& \textbf{24.33} & \textbf{82.46} \\

\bottomrule
\end{tabular}%
}

\par\smallskip
\begin{minipage}{\textwidth}
\scriptsize
Models use the omnidirectional $W$ channel or all four FOA channels.
Enr.\ denotes an enrollment utterance.
Dashes indicate unused inputs or unreported scores.
\end{minipage}\par

\endgroup
\end{table*}

\subsection{Evaluating PhysHear-Sim}
\label{sec:sim_eval}

\paragraph{When do low frequencies help localization?}
On Motus~\cite{gotz2021motus}, lowering the high-pass cutoff
from 710 to 20\,Hz raises azimuth accuracy within $20^\circ$
from 36.4\% to 68.2\% on 22 strongly occluded paths but lowers
it from 88.5\% to 83.1\% on 3,298 line-of-sight paths
(Fig.~\ref{fig:motus}a).

\paragraph{How well does DG match measurements?}
Figure~\ref{fig:arpege_validation}a compares measured and
simulated magnitude responses for one path in
ARPEGE~\cite{pascalprieto2026arpege}. Across six rooms,
the mean Pearson correlation with measurements over 63--250\,Hz
is 0.703 for DG and 0.079 for SoundSpaces~2.0~\cite{chen2022soundspaces}
(Fig.~\ref{fig:arpege_validation}b).
DG achieves higher correlations on all 40 held-out paths
(Appendix Fig.~\ref{fig:arpege_rooms}c) and lower FOA
directional-spectrum MAE in every room
(Fig.~\ref{fig:arpege_validation}c).
Calibrating materials with two measured RIRs per room reduces
$T_{30}$ error on held-out paths
(Appendix Table~\ref{tab:arpege_calibration}).

\paragraph{How efficient is SBAP?}
In a furnished HomeWorld residence~\cite{li2026homeworld},
P4 DG takes an estimated 42,716\,s to generate 0.5\,s RIRs
for 116 combinations of source position and room connectivity
(Appendix Fig.~\ref{fig:sbap_scene}).
Doorway coupling cuts SBAP precomputation time from 1,665
to 274\,s ($6.1\times$ speedup), with a mean relative
complex-spectrum error of 2.50\% against P4 DG over
20--710\,Hz (Fig.~\ref{fig:sbap_runtime}b).
With cached receiver readouts, all 116 queries take 0.12\,s.

\subsection{Main Results on PhysHear-Bench}
\label{sec:bench_results}

On the multi-source benchmark (Table~\ref{tab:environmental_sound}),
zero-shot models struggle to associate sound events with their
locations. With FOA input, Qwen3.8-Omni-Flash achieves 45.55\%
F1 for event recognition but only 10.40\% when the direction
must also match. Fine-tuning Qwen2.5-Omni raises event-class
F1 from 39.90\% to 77.02\%. Combining it with the FOA Expert
yields 61.63\% class--direction F1.
PhysHear-Omni further improves this score to 72.95\%
and raises direction-conditioned event recognition accuracy
from 60.20\% to 80.20\%. It also outperforms the cascade on
all four spatial reasoning tasks, with the largest gain in
room localization (34.07\% to 66.67\%).

A similar pattern emerges on the multi-speaker benchmark
(Table~\ref{tab:spatial_speech}).
The cascade and PhysHear-Omni achieve comparable
all-speaker WERs (12.74\% vs.\ 12.15\%) and speaker
localization scores (83.83\% vs.\ 83.97\%).
However, when the target speaker is specified by direction,
PhysHear-Omni reduces WER from 47.22\% to 24.33\%.
It also improves target-speaker localization accuracy by
11.08 and 21.05 percentage points given an enrollment
utterance and a spoken phrase, respectively.
These results highlight the ability of
PhysHear-Omni to associate speaker identity and
speech content with spatial location.

\begin{table}[t]
\centering
\caption{\textbf{Speaker localization ablations (\%).}
Recall and localization F1 use a $20^\circ$ azimuth tolerance.
Bold marks the best score within each group.}
\label{tab:physhear_speech_ablations}
\begingroup
\scriptsize
\setlength{\tabcolsep}{2pt}
\renewcommand{\arraystretch}{1.12}
\begin{tabular*}{\columnwidth}{@{\extracolsep{\fill}}llcccc@{}}
\toprule
\multicolumn{2}{@{}l}{\textit{(a) Renderer}}
& \multicolumn{2}{c}{Speaker recall}
& \multicolumn{2}{c@{}}{Overall} \\
\cmidrule(r){1-2}\cmidrule(lr){3-4}\cmidrule(l){5-6}
Test & Train & Unoccluded & Occluded & Count acc. & Loc. F1 \\
\midrule
\multirow{2}{*}{GA}
& GA     & 90.03 & \textbf{40.76} & \textbf{89.78} & \textbf{79.76} \\
& Hybrid & \textbf{91.04} & 25.10 & 88.74 & 76.15 \\
\cmidrule{1-6}
\multirow{2}{*}{Hybrid}
& GA     & 90.22 & 50.91 & \textbf{89.66} & 82.38 \\
& Hybrid & \textbf{92.02} & \textbf{66.60} & 87.56 & \textbf{87.69} \\
\midrule
\multicolumn{4}{@{}l}{\textit{(b) FOA encoder on hybrid mixtures}}
& Count acc. & Loc. F1 \\
\midrule
\multicolumn{4}{@{}l}{FOA only}
& 92.06 & 90.10 \\
\multicolumn{4}{@{}l}{FOA + pretrained AuT}
& 93.60 & 92.03 \\
\multicolumn{4}{@{}l}{FOA + adapted AuT}
& \textbf{94.62} & \textbf{92.45} \\
\bottomrule
\end{tabular*}
\endgroup
\end{table}

\subsection{Ablation Studies}
\label{sec:physhear_ablations}

\paragraph{Training with hybrid simulation.}
We train FOA localizers on speech mixtures rendered with
either geometric acoustics (GA) or our hybrid solver
(Table~\ref{tab:physhear_speech_ablations}a).
On the hybrid test set, localization F1 rises from 82.38\%
with GA training to 87.69\% with hybrid training.
Recall improves most for occluded speakers (50.91\% to 66.60\%).
This is consistent with our finding in Sec.~\ref{sec:sim_eval}
that low-frequency cues aid localization when the direct path
is blocked.

\paragraph{Fusing AuT and FOA features.}
On hybrid mixtures, the FOA encoder with local cross-attention
to pretrained AuT features outperforms the standalone encoder
in both speaker counting and localization
(Table~\ref{tab:physhear_speech_ablations}b).
Localization F1 rises from 90.10\% to 92.03\%.
The model with the far-field-adapted AuT achieves 92.45\%.

\begin{table}[!ht]
\centering
\caption{\textbf{Multi-view source association (\%).}
Both methods use the same anchor view and fusion rule.}
\label{tab:physhear_views}
\begingroup
\scriptsize
\setlength{\tabcolsep}{2pt}
\renewcommand{\arraystretch}{1.12}
\begin{tabular*}{\columnwidth}{@{\extracolsep{\fill}}cccccccc@{}}
\toprule
\multirow{2}{*}{Views} & \multirow{2}{*}{Count acc.}
& \multicolumn{2}{c}{Class F1}
& \multicolumn{2}{c}{Class--direction F1}
& \multicolumn{2}{c@{}}{Class--distance F1} \\
\cmidrule(lr){3-4}\cmidrule(lr){5-6}\cmidrule(l){7-8}
& & Order & Hungarian & Order & Hungarian & Order & Hungarian \\
\midrule
1 & 81.87 & \multicolumn{2}{c}{80.87}
& \multicolumn{2}{c}{66.99} & \multicolumn{2}{c@{}}{63.06} \\
\midrule
2 & 86.45 & 81.39 & 82.54 & 69.19 & 69.95 & 62.19 & 63.47 \\
3 & \textbf{86.65} & 83.35 & 84.88 & 71.88 & 74.17 & 67.23 & 68.38 \\
4 & 86.25 & 83.64 & \textbf{84.93} & 73.87 & \textbf{76.41}
  & 67.11 & \textbf{69.18} \\
\bottomrule
\end{tabular*}
\endgroup
\end{table}

\paragraph{Matching sources across views.}
The agent observes the same scene at roughly 1\,m intervals
along its path. PhysHear-Omni processes each view
independently. We use the agent's poses to map predicted
source locations to a common frame, then apply Hungarian
matching based on location, event class, and relative output rank.
With a single view, class--direction F1 is 66.99\%.
Fusing four views raises F1 to 73.87\% when we pair predictions
by output order and to 76.41\% with Hungarian matching
(Table~\ref{tab:physhear_views}).

\subsection{Sim-to-Real Transfer on STARSS23}
\label{sec:physhear_real_transfer}

We train FOA Experts on synthetic mixtures and test them on
an 8-class subset of STARSS23~\cite{shimada2023starss23}
with nearly stationary sources. We map the 40-class expert's
predictions to the target classes at inference ($40\!\to\!8$).
For direct 8-class training, we generate mixtures using
aggregate statistics from the STARSS23 \texttt{dev-train}
annotations.

For both renderers, the 8-class experts outperform their
40-class counterparts on all four metrics
(Table~\ref{tab:physhear_real_transfer}).
Among the 8-class models, hybrid training yields higher
class F1 and counting accuracy, while GA yields higher
localization F1. Joint F1 is similar for hybrid training
and GA.

\begin{table}[t]
\centering
\caption{\textbf{FOA Expert transfer to eight STARSS23 classes (\%).}
We weight source counts (1--4) equally. Loc.\ and Joint F1
use a $20^\circ$ tolerance. Joint F1 also requires a class match.}
\label{tab:physhear_real_transfer}
\begingroup
\scriptsize
\setlength{\tabcolsep}{2pt}
\renewcommand{\arraystretch}{1.12}
\begin{tabular*}{\columnwidth}{@{\extracolsep{\fill}}llcccc@{}}
\toprule
Protocol & Renderer & Class F1 & Count acc. & Loc. F1 & Joint F1 \\
\midrule
\multirow{2}{*}{$40\!\to\!8$ mapping}
& GA     & \textbf{34.00} & 27.25 & 55.80 & \textbf{27.14} \\
& Hybrid & 25.28 & \textbf{28.73} & \textbf{56.95} & 18.02 \\
\midrule
\multirow{2}{*}{8-class training}
& GA     & 60.21 & 39.12 & \textbf{60.48} & \textbf{44.79} \\
& Hybrid & \textbf{62.66} & \textbf{42.99} & 58.69 & 44.56 \\
\bottomrule
\end{tabular*}
\endgroup
\end{table}

%% file: sec/5_conclusion.tex
\section{Conclusion}
\label{sec:conclusion}

In this paper, we introduced PhysHear, a framework
for learning and evaluating embodied spatial hearing.
By combining spatial-basis reuse with doorway coupling,
PhysHear-Sim enables dense spatial sampling while
capturing low-frequency wave effects. Its integration with
Isaac Sim aligns FOA audio and $360^\circ$ panoramas with
the agent's pose. We used the resulting data to build
PhysHear-Bench for multi-source and multi-speaker
perception. We further developed PhysHear-Omni,
which fuses spatial and semantic audio features to associate
concurrent sounds with their locations. Our experiments show
that this approach improves both target selection by direction
and reasoning about spatial relations among sound sources.

%% file: sec/appendix.tex
\let\addcontentsline\ICMLAppendixAddContentsLine
\startcontents[supp]

\section*{Appendix Contents}
\printcontents[supp]{}{1}[2]{}
\medskip

\input{sec/appendix_auralsim}
\input{sec/appendix_bench}
\input{sec/appendix_omni}
\input{sec/appendix_experiments}

\stopcontents[supp]

%% file: sec/appendix_auralsim.tex
\clearpage
\section{Acoustic Simulation with \textsc{PhysHear-Sim}}
\label{sec:supp_aural_sim}

PhysHear-Sim renders sound and RGB from the same indoor scene.
At a fixed pose and door state, the acoustic output is a room impulse
response (RIR) for each source and receiver channel. We derive the
low-frequency operator for this response, show how it can be reused
across endpoint positions and door states, and combine it with
geometrical acoustics to render broadband audio.


\subsection{Hybrid Wave--Geometric Solver}
\label{sec:supp_hybrid_solver}

\paragraph{Wave equation and wall response.}
A monopole at $\mathbf x_s$ emits a Gaussian volume-velocity pulse
$Q(t)$. In the initially quiescent air domain $\Omega$, pressure $p$
and particle velocity $\mathbf v$ satisfy
\begin{equation}
\begin{aligned}
 (\rho_0c^2)^{-1}\partial_t p+\nabla\!\cdot\mathbf v
     &=Q(t)\delta(\mathbf x-\mathbf x_s),\\
 \rho_0\partial_t\mathbf v+\nabla p&=\mathbf 0 .
\end{aligned}
\label{eq:supp_acoustic_pde}
\end{equation}
where $\rho_0$ and $c$ are the air density and sound speed.
At a wall of material $m$, the outward normal velocity
$v_n=\mathbf v\cdot\mathbf n$ satisfies the local boundary condition
\begin{equation}
 Z_0\widehat v_n=y_m(s)\widehat p,\qquad
 y_m(s)=y_{m,\infty}+\sum_j\frac{r_{mj}}{s-\lambda_{mj}} .
\label{eq:supp_admittance}
\end{equation}
Here $Z_0=\rho_0c$. Both wave solvers use the same admittance, with
poles in the open left half-plane and complex terms in conjugate pairs.
In the time domain, each pole adds a memory variable
$\dot z_{mj}=\lambda_{mj}z_{mj}+p$.

\paragraph{Full-order DG reference.}
On each tetrahedron $K$, we represent $u=p/Z_0$ and each velocity
component using polynomials of degree at most four (35 coefficients each).
Integration by parts with test functions $\eta$ and
$\boldsymbol\zeta$ gives
\begin{equation}
\begin{aligned}
 (\partial_t u_h,\eta)_K
   &= c(\mathbf v_h,\nabla\eta)_K
      -c\langle v_n^\star,\eta\rangle_{\partial K}\\
   &\quad+cQ(t)\,\delta_{K,K_s}\eta(\mathbf x_s),\\
 (\partial_t\mathbf v_h,\boldsymbol\zeta)_K
   &=c(u_h,\nabla\!\cdot\boldsymbol\zeta)_K\\
   &\quad-c\langle u^\star,\boldsymbol\zeta\cdot\mathbf n
                       \rangle_{\partial K}.
\end{aligned}
\label{eq:supp_dg_weak}
\end{equation}
Here $K_s$ contains the source. On interior faces, we measure both
normal velocities along $\mathbf n$ from the minus to the plus side.
With $\{q\}=(q^-+q^+)/2$ and $[q]=q^--q^+$, the upwind traces are
\begin{equation}
 u^\star=\{u\}+\tfrac12[v_n],\qquad
 v_n^\star=\{v_n\}+\tfrac12[u].
\label{eq:supp_dg_flux}
\end{equation}
At walls, we impose $\widehat v_n^\star=y_m(s)\widehat u^-$ and
preserve the outgoing characteristic
$\widehat u^\star+\widehat v_n^\star=\widehat u^-+\widehat v_n^-$.
We advance the field and wall variables with a low-storage
Runge--Kutta scheme adapted from libParanumal~\cite{melander2024dg}.
One solve per source yields the pressure at all receivers.

\paragraph{Geometrical acoustics and source calibration.}
We combine the image-source method~\cite{allen1979image} and ray
tracing to obtain the high-frequency response in each channel,
\begin{equation}
 H_{\rm GA}(f)=
 \sum_{\gamma\in\mathcal P_{\leq4}} a_\gamma(f)
          e^{-i2\pi f L_\gamma/c}+H_{\rm RT}(f).
\label{eq:supp_ga}
\end{equation}
$\mathcal P_{\leq4}$ contains the direct path when unobstructed
and valid specular paths up to fourth order. Each path has length
$L_\gamma$ and gain $a_\gamma$ accounting for spreading, air absorption
and reflections. We trace rays from the receiver and subtract the
specular energy already modeled by image sources. The remaining
scattered and higher-order energy yields $H_{\rm RT}$.

To match the pressure scales, we deconvolve the simulated pressure
$p_r(t)$ with the delay-free reference $p_0(t)=\rho_0\dot Q(t)/(4\pi r_0)$
at $r_0=1\,\mathrm{m}$. In the frequency domain,
\begin{equation}
 H_{\rm LF}(f)=
 \frac{P_r(f)\,\overline{P_0(f)}}{|P_0(f)|^2+\epsilon},
 \qquad \epsilon=\bigl(10^{-7}\max_\nu |P_0(\nu)|\bigr)^2 .
\label{eq:supp_calibration}
\end{equation}
This preserves the propagation delay. We set $H_{\rm LF}(0)=0$
because $P_0(0)=0$.

\paragraph{First-order Ambisonics.}
For residential scenes, we sample $H_{\rm LF}$ every 0.5\,Hz.
The response at the receiver $\mathbf x$ gives $W$. For $f>0$,
we compute the directional channels
by centered differences along each Cartesian axis with $h=5$\,mm,
\[
 D_d(f)=\frac{H_{\rm LF}(\mathbf x+h\mathbf e_d,f)-
 H_{\rm LF}(\mathbf x-h\mathbf e_d,f)}
 {2h\,i(2\pi f/c)},\qquad d\in\{x,y,z\}.
\]
We set $D_d(0)=0$. For each geometric arrival, the unit vector
$\mathbf d$ points from the receiver back along the ray.
The plane-wave weights for $(W,Y,Z,X)$ are $(1,d_y,d_z,d_x)$
in the ACN/SN3D convention.

\paragraph{Frequency crossover.}
We align both branches to the emission time and blend their complex
responses per channel~\cite{treble_hybridization}. For $f\geq0$, the
wave weight tapers between $f_1=500$ and $f_2=710\,\mathrm{Hz}$,
\begin{equation}
 w(f)=
 \begin{cases}
 1,&0\leq f\leq f_1,\\
 \tfrac12[1+\cos(\pi t_f)],& f_1<f<f_2,\\
 0,& f\geq f_2,
 \end{cases}
 \quad t_f=\dfrac{f-f_1}{f_2-f_1}.
\label{eq:supp_wave_weight}
\end{equation}
Let $B_{20}$ denote the squared magnitude of a second-order
20\,Hz Butterworth high-pass filter. Applying this zero-phase
correction to the wave response gives
\begin{equation}
\begin{aligned}
 H_{\rm hyb}(f)&=w(f)B_{20}(f)H_{\rm LF}(f)\\
               &\quad+[1-w(f)]H_{\rm GA}(f),\\
 h(t)&=\mathcal F^{-1}\{H_{\rm hyb}\}(t).
\end{aligned}
\label{eq:supp_hybrid_crossover}
\end{equation}
In residential scenes, both renderers reuse the same geometric
paths and the residual field estimated from 32,768 rays. To avoid
circular wraparound, we compute a 2\,s inverse FFT at 32\,kHz and
retain the first second.

\subsection{Spatial-Basis Acoustic Propagation and Doorway Coupling}
\label{sec:supp_sbap}

\paragraph{Restricting the P4 equations to a spatial basis.}
At Laplace frequency $s$, eliminating the wall memory variables from
Eq.~\eqref{eq:supp_dg_weak} gives $L_h(s)x_h=b_h(\mathbf x_s)$ for
a unit volume-velocity source. The pressure at $\mathbf x_r$ is
$T_h=\ell_h(\mathbf x_r)^\top x_h$.

SBAP uses separate pressure and velocity bases. We assemble the P4
pressure mass and stiffness matrices $M_p,K_p$ with shared nodes
across interior faces. Starting from geometry-dependent trial
functions, we apply the shifted inverse iteration
\begin{equation}
 U_{j+1}=\operatorname{orth}_{M_p}\!
 \left[(K_p+\eta_0 M_p)^{-1}M_pU_j\right],\qquad \eta_0>0.
\label{eq:supp_inverse_filter}
\end{equation}
Rayleigh--Ritz projection in the filtered space yields the pressure
basis $\{\phi_j\}$. We construct the velocity basis
$\{\boldsymbol\psi_j\}$ from the pressure gradients by enforcing
continuous normal traces in a degree-four $H(\mathrm{div})$ space.
Thus $[u_h]=[v_{n,h}]=0$ on interior faces. On material walls the
velocity basis has zero normal trace, while the numerical flux
$y_m\widehat u_h$ enters the pressure equation.

For a domain without artificial apertures, let $V=\operatorname{diag}(V_p,V_v)$
embed the two bases into the discontinuous P4 space. We normalize
them in the acoustic mass matrix $M_h$ so that $V^\top M_hV=I$.
Galerkin projection of Eq.~\eqref{eq:supp_dg_weak} then gives
\begin{equation}
 L_V(s)=V^\top L_h(s)V
  =\begin{bmatrix}
     sI_p+D(s)&-G\\ G^\top&sI_v
    \end{bmatrix}.
\label{eq:supp_sbap_galerkin}
\end{equation}
Here $I_p$ and $I_v$ are identity matrices on the reduced pressure
and velocity spaces. We separate propagation from wall response~\cite{sampedro2022reduced}
through the blocks
\begin{equation}
\begin{aligned}
 G_{ij}&=c\int_\Omega\nabla\phi_i\cdot\boldsymbol\psi_j\,dV,\\
 (M_{\Gamma,m})_{ik}&=\int_{\Gamma_m}\phi_i\phi_k\,dS,\\
 D(s)&=c\sum_m y_m(s)M_{\Gamma,m},
\end{aligned}
\label{eq:supp_sbap_blocks}
\end{equation}
where $\Gamma_m$ comprises faces of material $m$. Only $y_m(s)$
depends on frequency in each wall term.

\paragraph{Source and receiver queries.}
Let $\Phi(\mathbf x)=(\phi_1(\mathbf x),\ldots,\phi_{n_p}(\mathbf x))^\top$
denote the pressure basis evaluated by P4 interpolation.
A unit source contributes $c\Phi(\mathbf x_s)$ to the pressure
block and zero to the velocity block. For reduced coefficients
$(q,\nu)$ and $s\ne0$, the second row of
Eq.~\eqref{eq:supp_sbap_galerkin} gives $\nu=-G^\top q/s$.
Substitution yields
\begin{equation}
\begin{aligned}
 A(s)&=sI_p+D(s)+s^{-1}GG^\top,\\
 A(s)q&=c\Phi(\mathbf x_s),\\
 T_V(\mathbf x_r,\mathbf x_s;s)&=Z_0\,\Phi(\mathbf x_r)^\top q .
\end{aligned}
\label{eq:supp_sbap_query}
\end{equation}
Multiplying the transfer $T_V$ by $\widehat Q(s)$ gives the
pressure before the one-metre calibration in
Eq.~\eqref{eq:supp_calibration}. For sources $X=(\mathbf x_1,\ldots,\mathbf x_N)$,
we collect their basis values in the columns of $\Phi_X$ and
compute the responses in a single batch,
\begin{equation}
\begin{aligned}
 F_X(s)&=A(s)^{-1}c\Phi_X,\\
 T_V(\mathbf x_r,X;s)&=Z_0\,\Phi(\mathbf x_r)^\top F_X(s).
\end{aligned}
\label{eq:supp_sbap_multiple}
\end{equation}
Once $F_X$ is available, moving the receiver changes only the
readout row. Conversely, for a fixed receiver we can cache
$Z_0\Phi(\mathbf x_r)^\top A(s)^{-1}$ and apply it to new source loads.

\paragraph{Spatial projection error.}
Assume the same mesh, numerical fluxes, face integration and wall
model as in the full DG system. Let $z=(q,\nu)$ be the exact solution of
$L_Vz=V^\top b_h$ and $r_h=b_h-L_hVz$ the full DG residual. When both systems are invertible,
\begin{equation}
\begin{aligned}
 V^\top r_h&=0,\qquad x_h-Vz=L_h^{-1}r_h,\\
 T_h-T_V&=\ell_h^\top L_h^{-1}r_h,\\
 |T_h-T_V|&\leq
 \|\ell_h\|_2\,\|r_h\|_2/\sigma_{\min}(L_h).
\end{aligned}
\label{eq:supp_sbap_output_error}
\end{equation}
All norms use the same full DG coordinates. This bound isolates
spatial projection error, which vanishes if $x_h$ lies in the
retained space.

\paragraph{Doorway coupling.}
\label{sec:supp_door_coupling}
We partition the domain at doorways and enrich each room basis
with pressure and normal-velocity traces. Let $\Pi_\Gamma$ return
coefficients in a common doorway basis orthonormal under the face
mass matrix. Using each room's outward normal, we define the
incoming and outgoing numerical characteristics in pressure units,
\begin{equation}
 a=\Pi_\Gamma(\widehat p^\star-Z_0\widehat v_n^\star),\qquad
 b=\Pi_\Gamma(\widehat p^\star+Z_0\widehat v_n^\star).
\label{eq:supp_door_traces}
\end{equation}
In room $i$, we impose $a_i$ weakly through the numerical flux and
take $b_i$ from the outgoing characteristic of the interior field.
Let $L_i^\Gamma$ denote the reduced room operator including the
doorway fluxes, $E_i$ the incoming map and $C_i$ the outgoing
readout. Eliminating the room state $z_i$ gives
\begin{equation}
\begin{aligned}
 L_i^\Gamma z_i&=f_i+E_i a_i,\qquad b_i=C_i z_i,\\
 b_i&=S_i a_i+g_i,\\
 S_i&=C_i(L_i^\Gamma)^{-1}E_i,\quad
 g_i=C_i(L_i^\Gamma)^{-1}f_i .
\end{aligned}
\label{eq:supp_door_relations}
\end{equation}
Only the source room has a nonzero load $f_i$. We assemble
$S=\operatorname{diag}(S_i)$ and stack the source terms in $g$.
The door configuration $d$ sets $a=J_db$. For a doorway $\Gamma$
between rooms $i$ and $j$, the corresponding blocks satisfy
\begin{equation}
 (a_{i,\Gamma},a_{j,\Gamma})=
 \begin{cases}
 (b_{j,\Gamma},b_{i,\Gamma}), &\text{open},\\
 (R_d b_{i,\Gamma},R_d b_{j,\Gamma}), &\text{closed},
 \end{cases}
 \quad R_d(s)=\frac{1-y_d(s)}{1+y_d(s)} .
\label{eq:supp_door_reflection}
\end{equation}
Since $\Pi_\Gamma\widehat p^\star=(a+b)/2$ and
$Z_0\Pi_\Gamma\widehat v_n^\star=(b-a)/2$, exchanging outgoing
waves enforces equal pressure and opposite outward velocities
in the retained trace space~\cite{chen2017coupling}. For a door
with no transmission and uniform normalized admittance $y_d$, imposing
$Z_0\widehat v_n^\star=y_d\widehat p^\star$ gives the reflection
coefficient $R_d$, which equals one for a rigid door.

Eliminating $b$ leaves only doorway unknowns,
\begin{equation}
 (I-J_d S)a=J_dg .
\label{eq:supp_door_system}
\end{equation}
Let $T^{(0)}$ be the receiver pressure for a unit source with zero
incoming waves. The row $k_r^\top$ maps incoming waves at the doorways of
the receiver's room to pressure at $\mathbf x_r$. The coupled transfer is
\begin{equation}
 T_d(\mathbf x_r,\mathbf x_s;s)
 =T^{(0)}+k_r^\top(I-J_d S)^{-1}J_d g .
\label{eq:supp_door_output}
\end{equation}
We reuse the room scattering operators $S_i$ across door states and solve
Eq.~\eqref{eq:supp_door_system} with the updated $J_d$.
This elimination is exact within the chosen room and trace spaces.

\subsection{Multimodal Integration with Isaac Sim}
\label{sec:supp_isaac_integration}

We use the same OpenUSD transform to place a sounding object in
Isaac Sim and to locate its emission point in world coordinates.
The acoustic solver computes the FOA RIR for that point using
the same door configuration as the visual scene.

We derive the camera and receiver poses from their fixed extrinsics
relative to the robot base. We rotate the horizontal FOA channels
($X,Y$) into the robot frame so that the audio and $360^\circ$ RGB
panorama share the robot's heading as their azimuth reference.
Appendix~\ref{app:homes} details scene sampling and mixture generation.

\subsection{Low-Frequency Cues and Acoustic Validation}
\label{sec:supp_acoustic_validation}

\begin{figure}[!htbp]
  \centering
  \begin{minipage}[b]{0.29\linewidth}
    \centering
    \includegraphics[width=\linewidth]
    {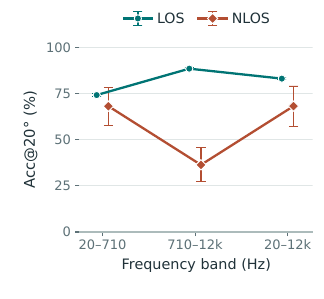}
    \par\small (a) Band ablation.
  \end{minipage}\hfill
  \begin{minipage}[b]{0.66\linewidth}
    \centering
    \includegraphics[width=\linewidth]
    {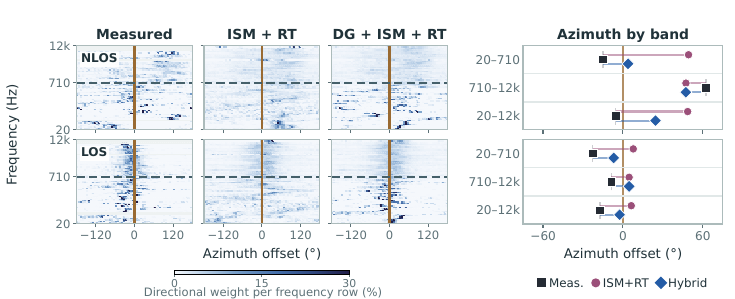}
    \par\small (b) Measured and simulated directional spectra.
  \end{minipage}
  \caption{\textbf{Low-frequency cues under occlusion in Motus.}
  (a) Azimuth accuracy in three frequency bands.
  (b) The geometric and hybrid simulations share the same response
  above 710\,Hz. The vertical line marks the true source direction.}
  \label{fig:motus}
\end{figure}

\paragraph{Frequency-band ablation.}
We convolve the same 5\,s speech clip with each measured RIR from
Motus~\cite{gotz2021motus}. A fixed estimator uses the FOA $W$, $X$,
and $Y$ channels to predict azimuth. Figure~\ref{fig:motus}a reports
the fraction of estimates within $20^\circ$ of the true azimuth for
3,298 line-of-sight (LOS) and 22 strongly occluded (NLOS) paths.

\begin{figure}[!htbp]
  \centering
  \includegraphics[width=\linewidth]
  {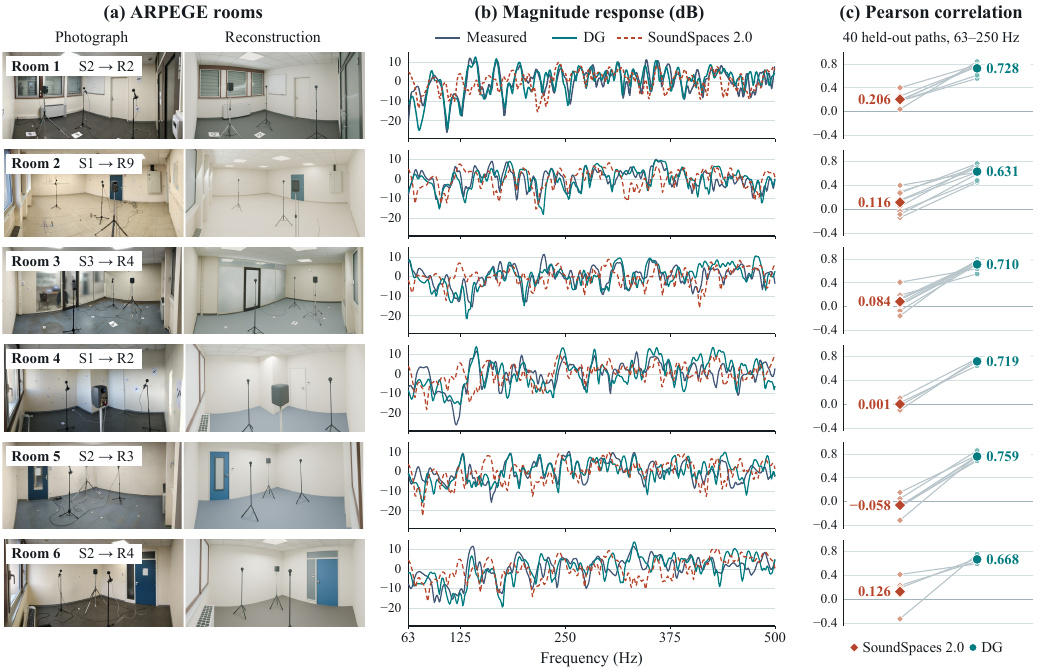}
  \caption{\textbf{ARPEGE validation.}
  (a) Photographs~\cite{pascalprieto2026arpege} and reconstructions.
  (b) Each room's held-out path with the highest DG correlation
  over 63--500\,Hz.
  (c) Paired correlations over 63--250\,Hz.
  Large markers show room means.}
  \label{fig:arpege_rooms}
\end{figure}

\paragraph{Validation against measured responses.}
We compare DG and SoundSpaces 2.0~\cite{chen2022soundspaces} at
matched positions in six ARPEGE rooms. For the 68 recordings of
40 held-out paths, we average repeated spectra in dB per path.
We compute Pearson's $r$ against each simulation over 63--250\,Hz
and average within and then across rooms
(Fig.~\ref{fig:arpege_rooms}c).

\paragraph{FOA directional spectra.}
Table~\ref{tab:app_arpege} covers 248 recordings of 56 paths, including
the calibration paths. We use the SBAP approximation of P4 DG. For 360 directions $\mathbf u$ on the unit sphere,
we compute the cardioid response $(W+\mathbf u^\top[X,Y,Z]^\top)/2$.
We smooth directional power and its spherical mean along frequency
with a Gaussian kernel ($\sigma=3$\,Hz). We normalize the power by the spherical mean,
floor the ratio at $0.005$, and convert it to dB. We average absolute deviations
from measured levels over directions and frequencies, then average
repeated recordings within each path.

\begin{table}[!htbp]
\centering
\caption{\textbf{ARPEGE results by room at 63--250\,Hz.}
Correlation uses held-out paths. Directional error uses all measured
paths. SS denotes SoundSpaces 2.0.}
\label{tab:app_arpege}
\small
\setlength{\tabcolsep}{3pt}
\begin{tabular*}{\linewidth}{@{\extracolsep{\fill}}lrrrrrrrr@{}}
\toprule
 & \multicolumn{4}{c}{Magnitude correlation $r$} &
   \multicolumn{4}{c}{FOA directional MAE (dB)} \\
\cmidrule(lr){2-5}\cmidrule(l){6-9}
Room & Paths & Recordings & P4 DG & SS & Paths & Recordings & SBAP & SS \\
\midrule
1 & 7 & 11 & 0.728 & 0.206 & 10 & 46 & 1.61 & 2.32 \\
2 & 9 & 15 & 0.631 & 0.116 & 12 & 54 & 1.54 & 2.48 \\
3 & 9 & 15 & 0.710 & 0.084 & 12 & 54 & 1.40 & 2.36 \\
4 & 4 & 8 & 0.719 & 0.001 & 6 & 24 & 1.65 & 2.53 \\
5 & 7 & 11 & 0.759 & $-0.058$ & 10 & 46 & 1.45 & 2.42 \\
6 & 4 & 8 & 0.668 & 0.126 & 6 & 24 & 1.62 & 2.70 \\
\bottomrule
\end{tabular*}
\end{table}

\clearpage

\begin{figure}[!htbp]
  \centering
  \includegraphics[width=\linewidth]{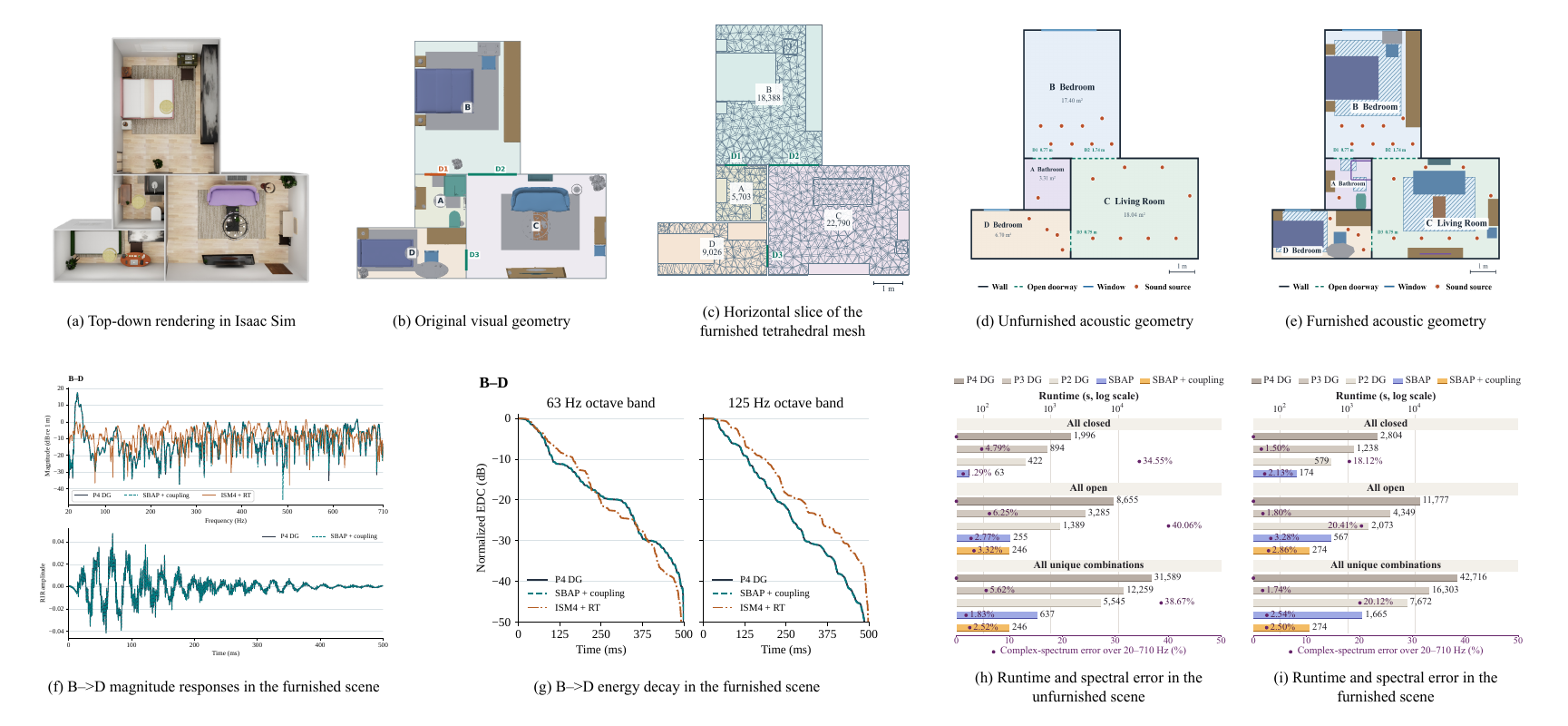}
  \caption{\textbf{Wave simulation in HomeWorld scene 00398.}
  (a--e) Isaac Sim rendering, visual geometry, tetrahedral mesh,
  and source positions in the unfurnished and furnished scenes.
  (f, g) Frequency and impulse responses and energy decay curves
  from room B to room D with doors D2 and D3 open.
  (h, i) Bars show runtime on a logarithmic scale. Dots show
  relative complex-spectrum error against fourth-order DG.}
  \label{fig:sbap_scene}
\end{figure}

\subsection{Spatial-Basis Reuse and Material Calibration}
\label{sec:supp_reuse_calibration}

\paragraph{Room configurations.}
HomeWorld~\cite{li2026homeworld} scene 00398 contains four rooms
connected in a chain (Fig.~\ref{fig:sbap_scene}a--e).
Rooms A through D contain 1, 8, 8, and 4 source positions,
respectively, and one fixed receiver each. The eight states of
the three doors yield ten distinct connected sets of rooms.
For each set, we pair every source in the set with the receiver
in its last room along the chain from A to D. This gives 21 pairs
for the four individual rooms, 74 for the five partially connected
sets, and 21 for the fully connected residence, for a total of
116 source--configuration pairs.

\paragraph{Spectral error.}
We compare each 0.5\,s response with the fourth-order DG (P4 DG)
solution on the same mesh. With all doors open, the furnished
mesh contains 55,907 tetrahedra. We use 64 trace functions on
each side of each doorway. For a simulated transfer function
$H$ and its reference $H_{\mathrm{DG}}$, we compute the relative
error over 20--710\,Hz using the same frequency weights as
the wave branch,
\begin{equation}
  \varepsilon =
  \frac{\lVert w B_{20}(H-H_{\mathrm{DG}})\rVert_2}
       {\lVert w B_{20}H_{\mathrm{DG}}\rVert_2}.
  \label{eq:supp_spectral_error}
\end{equation}
We average $\varepsilon$ across source--configuration pairs
and report the result as a percentage. In the furnished scene,
the mean error is 2.54\% for monolithic SBAP and 2.50\% for
SBAP with doorway coupling (Fig.~\ref{fig:sbap_scene}i).

\paragraph{Timing protocol.}
For each connected set $C$, we time a representative DG solve
on an RTX~4090. A single forward solve propagates sound from
one source to all receivers. We multiply the measured time by
the number of sources in $C$ and sum over the ten sets.
For P4 DG, this gives an estimated 42,716\,s in the
furnished scene.

\paragraph{Precomputation and queries.}
Monolithic SBAP builds a separate basis for each connected set.
With doorway coupling, we build four room bases and precompute
the interface operators for all eight door states. The all-open
and all-configurations bars in Fig.~\ref{fig:sbap_scene}h--i
therefore share the same precomputation cost for the coupled
solver. In the furnished scene, coupling reduces precomputation
from 1,665 to 274\,s. With the receiver readouts cached, all
116 queries take an additional 0.12\,s.

\begin{figure}[!htbp]
  \centering
  \includegraphics[width=0.70\linewidth]
  {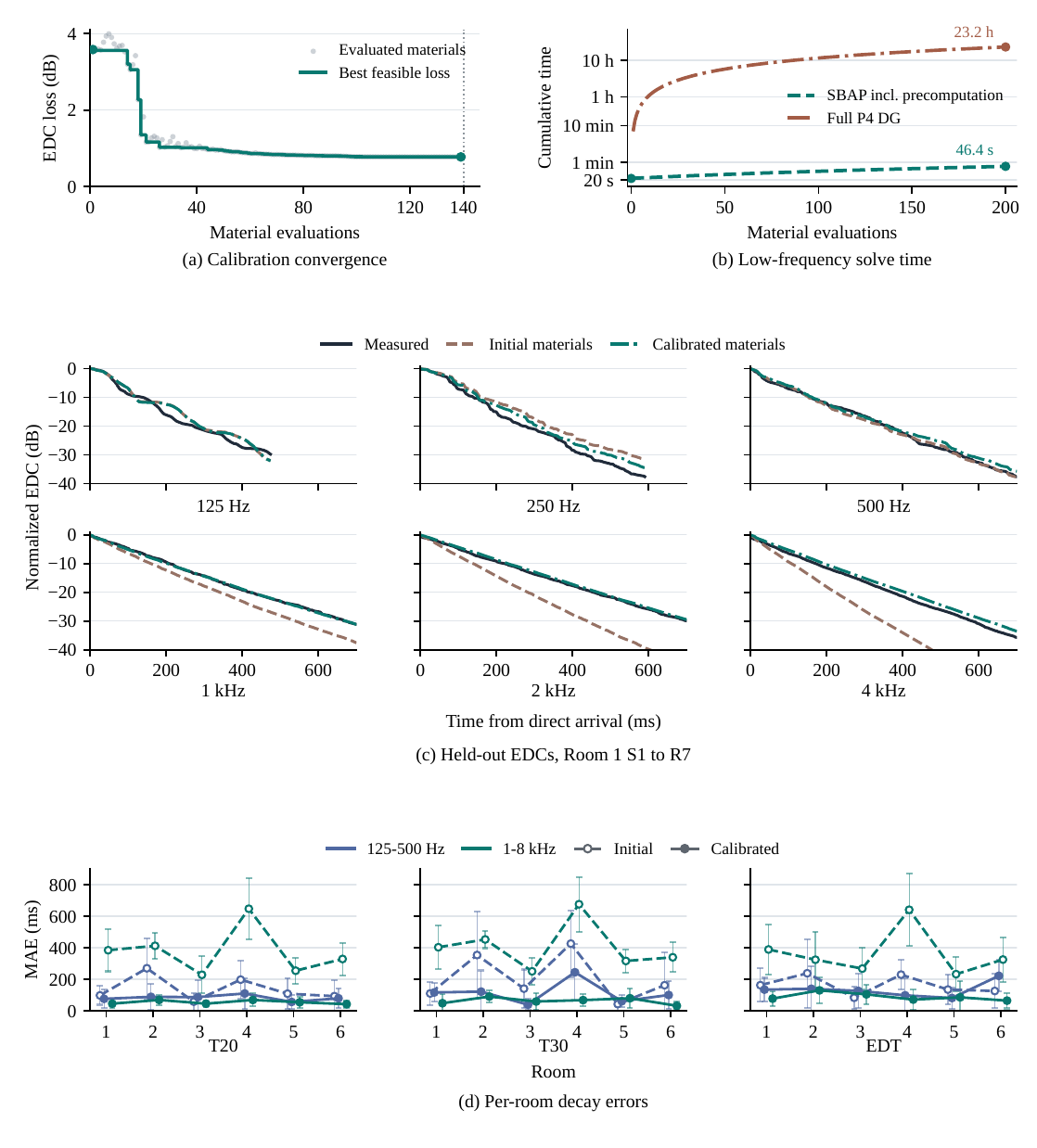}
  \caption{\textbf{Material calibration in ARPEGE.}
  (a) The Room~1 search stops after 140 material evaluations.
  (b) Estimated cumulative low-frequency solve time for up to
  200 evaluations on an RTX~4090 with 1.6\,s RIRs. Each P4 DG
  solve records eight receivers. SBAP includes basis construction
  and queries at the two calibration receivers.
  (c) Measured and simulated EDCs for the held-out path
  $\mathrm{S1}\to\mathrm{R7}$ in Room~1.
  (d) Per-room mean absolute errors. Error bars show one standard
  deviation across matched path--band pairs.}
  \label{fig:arpege_calibration}
\end{figure}

\clearpage
\paragraph{Material calibration.}
For each ARPEGE room, we use COBYQA~\cite{ragonneau2022cobyqa}
to fit material parameters to the energy decay curves (EDCs) of
two measured RIRs across eight octave bands
(Fig.~\ref{fig:arpege_calibration}). We evaluate the fit on
held-out paths. For Table~\ref{tab:arpege_calibration}, we average
absolute errors over paths within each band, then over valid bands
within each frequency range, and finally over the six rooms.

\begin{table}[!htbp]
  \centering
  \caption{\textbf{Material calibration on held-out ARPEGE paths.}
  Mean absolute errors before and after fitting. EDT denotes early decay time.}
  \label{tab:arpege_calibration}
  \begin{tabular*}{0.92\linewidth}
  {@{\extracolsep{\fill}}lcccccc@{}}
    \toprule
    & \multicolumn{2}{c}{$T_{20}$ (ms)}
    & \multicolumn{2}{c}{$T_{30}$ (ms)}
    & \multicolumn{2}{c}{EDT (ms)} \\
    \cmidrule(lr){2-3}
    \cmidrule(lr){4-5}
    \cmidrule(lr){6-7}
    Frequency range
    & Initial & Calibrated
    & Initial & Calibrated
    & Initial & Calibrated \\
    \midrule
    125--500\,Hz
    & 138.2 & 83.5
    & 206.5 & 114.4
    & 162.9 & 134.4 \\
    1--8\,kHz
    & 376.3 & 54.9
    & 406.7 & 63.6
    & 363.6 & 89.5 \\
    \bottomrule
  \end{tabular*}
\end{table}

%% file: sec/appendix_bench.tex
\clearpage
\section{Construction of \textsc{PhysHear-Bench}}
\label{app:bench}
\begingroup
\captionsetup{skip=4pt}
\setlength{\intextsep}{7pt plus 1pt minus 1pt}
\setlength{\textfloatsep}{9pt plus 1pt minus 1pt}
\setlength{\floatsep}{7pt plus 1pt minus 1pt}

\subsection{Multi-Source Scenes and Mixtures}
\label{app:homes}

We split 540 furnished homes from HomeWorld~\cite{li2026homeworld} by
residence and sample one or two receiver positions in each of 1,563 rooms.
Varying the heading gives six poses per training or development home and
eight per test home. We render three layouts per pose in
Isaac Sim~\cite{nvidiaisaacsim} (Fig.~\ref{fig:app_home_views}).

\begin{figure}[!htbp]
\centering
\includegraphics[width=.93\linewidth]{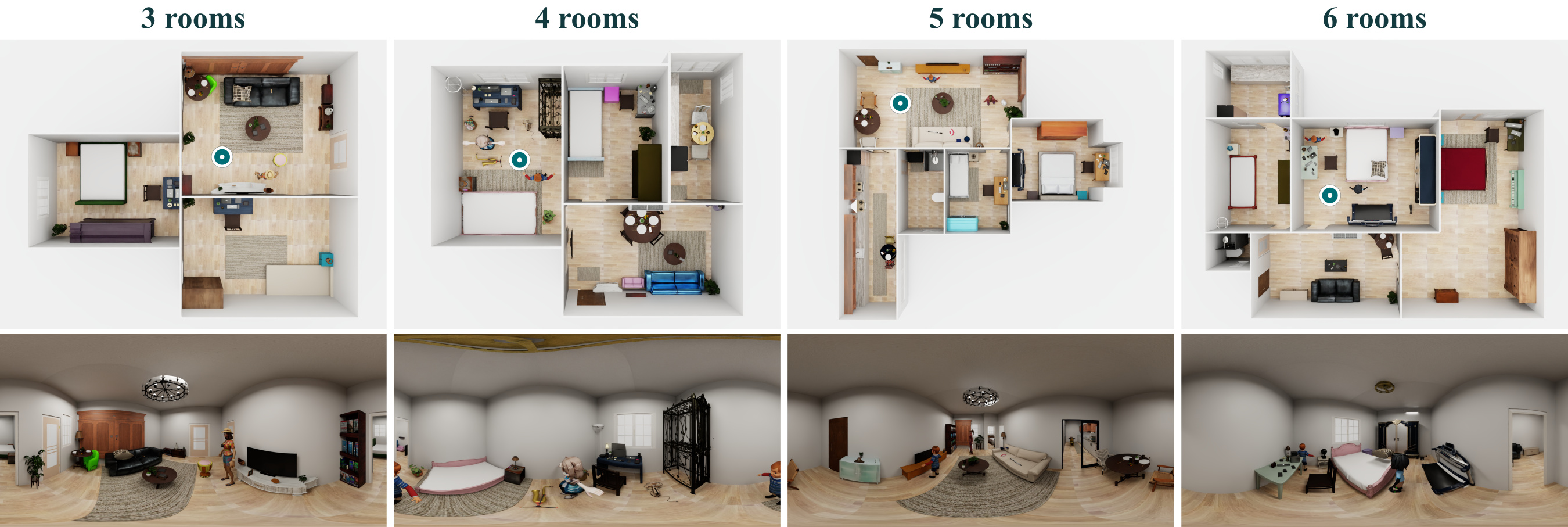}
\caption{\textbf{HomeWorld test scenes.} Each dot marks where the $360^\circ$ RGB panorama below was captured.}
\label{fig:app_home_views}
\end{figure}

\paragraph{Sounding objects and silent distractors.}
We screen and manually review assets from Objaverse~\cite{deitke2023objaverse},
Sketchfab~\cite{sketchfab} and other collections, retaining 2,195 potential
sound sources and 1,561 silent distractors (Fig.~\ref{fig:app_assets}).
The layouts use 2,963 distinct models, with no overlap in shape groups across
splits. We attach sounds to existing and inserted objects while keeping
the home's acoustic mesh fixed.

\begin{figure}[!htbp]
\centering
\includegraphics[width=.76\linewidth]{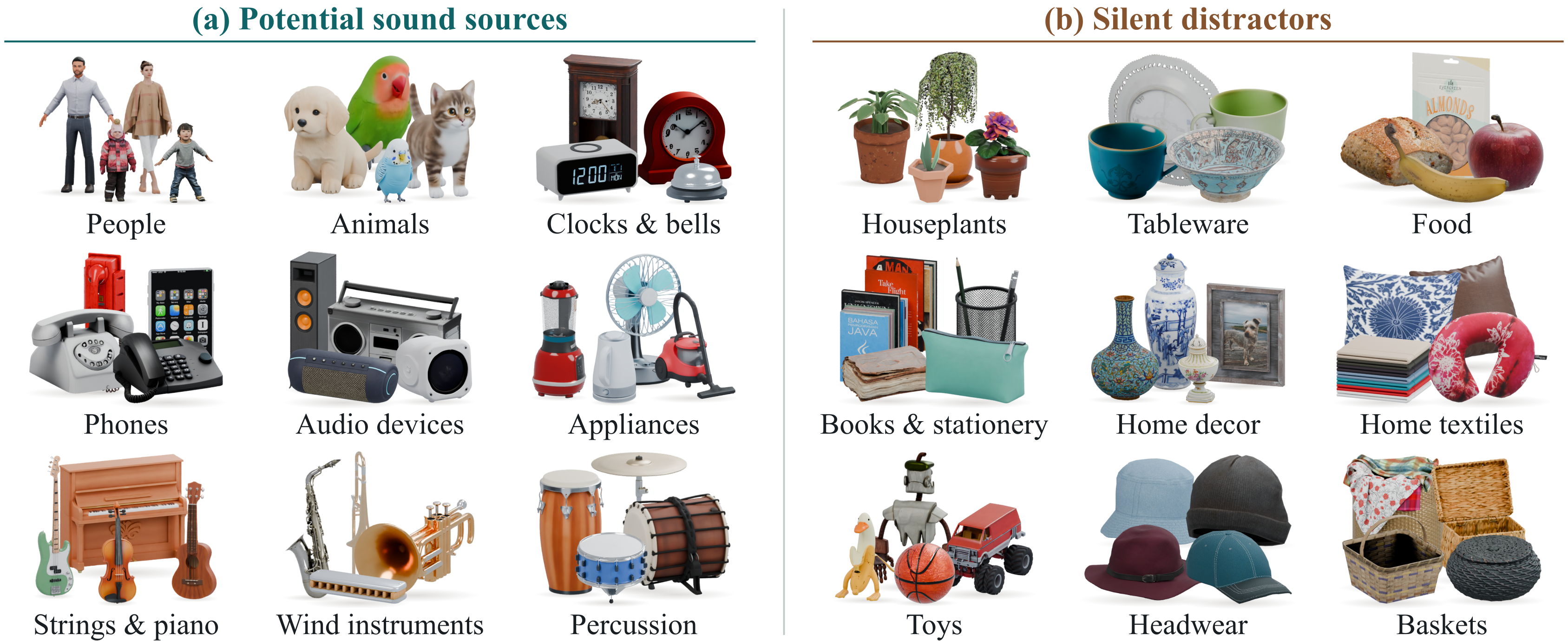}
\caption{\textbf{Examples of potential sound sources (a) and silent distractors (b).}}
\label{fig:app_assets}
\end{figure}

\paragraph{Scene sampling.}
Each layout has two to seven potential emitters and up to six silent
distractors. We vary which emitters sound without changing the panorama.
The 9,900 layouts in Table~\ref{tab:app_homes} cover living rooms (5,181),
bedrooms (3,888), kitchens or dining areas (810) and bathrooms (21).

\begin{table}[!htbp]
\centering
\caption{\textbf{Multi-source data by split.} Panorama and RIR counts include controlled variants.}
\label{tab:app_homes}
\footnotesize
\renewcommand{\arraystretch}{.97}
\setlength{\tabcolsep}{1.5pt}
\begin{tabular*}{\linewidth}{@{\extracolsep{\fill}}lrrrr@{\hspace{1.7em}}lrrrr@{}}
\toprule
Scene inventory & Train & Dev & Test & Total &
Generated data & Train & Dev & Test & Total \\
\cmidrule(r){1-5}\cmidrule(l){6-10}
Homes & 500 & 10 & 30 & 540 &
Object layouts & 9,000 & 180 & 720 & 9,900 \\
Rooms & 2,333 & 48 & 137 & 2,518 &
RGB panoramas & 9,911 & 213 & 890 & 11,014 \\
Sampled rooms & 1,432 & 28 & 103 & 1,563 &
RIRs per renderer & 39,413 & 829 & 3,293 & 43,535 \\
Receiver positions & 2,389 & 46 & 160 & 2,595 &
Mixtures per source count & 270,000 & 900 & 3,600 & 274,500 \\
Agent poses & 3,000 & 60 & 240 & 3,300 &
Base mixtures & 1,080,000 & 3,600 & 14,400 & 1,098,000 \\
Source models used & 1,368 & 138 & 213 & 1,719 &
Base audio (hours) & 3,000 & 10 & 40 & 3,050 \\
Distractor models used & 1,018 & 103 & 123 & 1,244 &
Controlled variants & 8,236 & 284 & 1,506 & 10,026 \\
\bottomrule
\end{tabular*}
\end{table}

\clearpage
\paragraph{Recording selection.}
We select 29,376 recordings (61.3 hours before segmentation) spanning
40 event classes with corresponding visual objects.(Table~\ref{tab:app_recordings}).

\begin{table}[!htbp]
\centering
\caption{\textbf{Source recordings by dataset and split.}
Each recording is counted once.}
\label{tab:app_recordings}
\small
\renewcommand{\arraystretch}{1.08}
\setlength{\tabcolsep}{4pt}
\begin{tabular*}{\linewidth}{@{\extracolsep{\fill}}lrrrr@{}}
\toprule
Dataset & Train & Dev & Test & Total \\
\midrule
FSD50K~\cite{fonseca2022fsd50k}
& 13,008 & 578 & 845 & 14,431 \\
AudioSet~\cite{gemmeke2017audioset}
& 2,742 & 625 & 1,072 & 4,439 \\
WavCaps~\cite{mei2024wavcaps}
& 3,206 & 200 & 336 & 3,742 \\
MusicCaps~\cite{agostinelli2023musiclm}
& 2,569 & 0 & 0 & 2,569 \\
LibriSpeech/ LibriTTS~\cite{panayotov2015librispeech,zen2019libritts}
& 2,042 & 0 & 0 & 2,042 \\
Other datasets & 1,991 & 75 & 87 & 2,153 \\
\midrule
\textbf{Total} & \textbf{25,558} & \textbf{1,478}
& \textbf{2,340} & \textbf{29,376} \\
\bottomrule
\end{tabular*}
\par\smallskip
\begin{minipage}{\linewidth}
\footnotesize
Other datasets include TinySOL~\cite{cella2020tinysol},
ReaLISED~\cite{mohino2022realised},
Medley-solos-DB~\cite{lostanlen2018medleysolos},
ESC-50~\cite{piczak2015esc}, Freesound~\cite{font2013freesound},
NSynth~\cite{engel2017nsynth}, Clotho~\cite{drossos2020clotho},
and AID~\cite{gotz2022aid}.
\end{minipage}
\end{table}

\paragraph{Mixture generation.}
Each 10\,s mixture contains one to four emitters separated by more
than $15^\circ$ in azimuth. Each source count occurs equally often
within each split. We set each dry segment's RMS amplitude to
$0.05\times10^{g/20}$ for an integer gain $g$ from $-6$ to $3$\,dB,
convolve it with its FOA RIR and sum the signals at their sampled onsets.
We store 1\,s RIRs at 32\,kHz in ACN order $(W,Y,Z,X)$ with SN3D
normalization. During training, we rotate the FOA signals and shift
the panorama by the same multiple of $45^\circ$. Development and test
mixtures retain the original heading.

\paragraph{Event distribution.}
Each active emitter contributes one source instance, even when multiple
emitters share an event class. The 1,098,000 base mixtures contain
2,745,000 instances. Ringing phones account for 1.28\% of the recordings
and 11.77\% of the instances (Fig.~\ref{fig:app_events}).

\begin{figure}[!htbp]
\centering
\includegraphics[width=\linewidth]{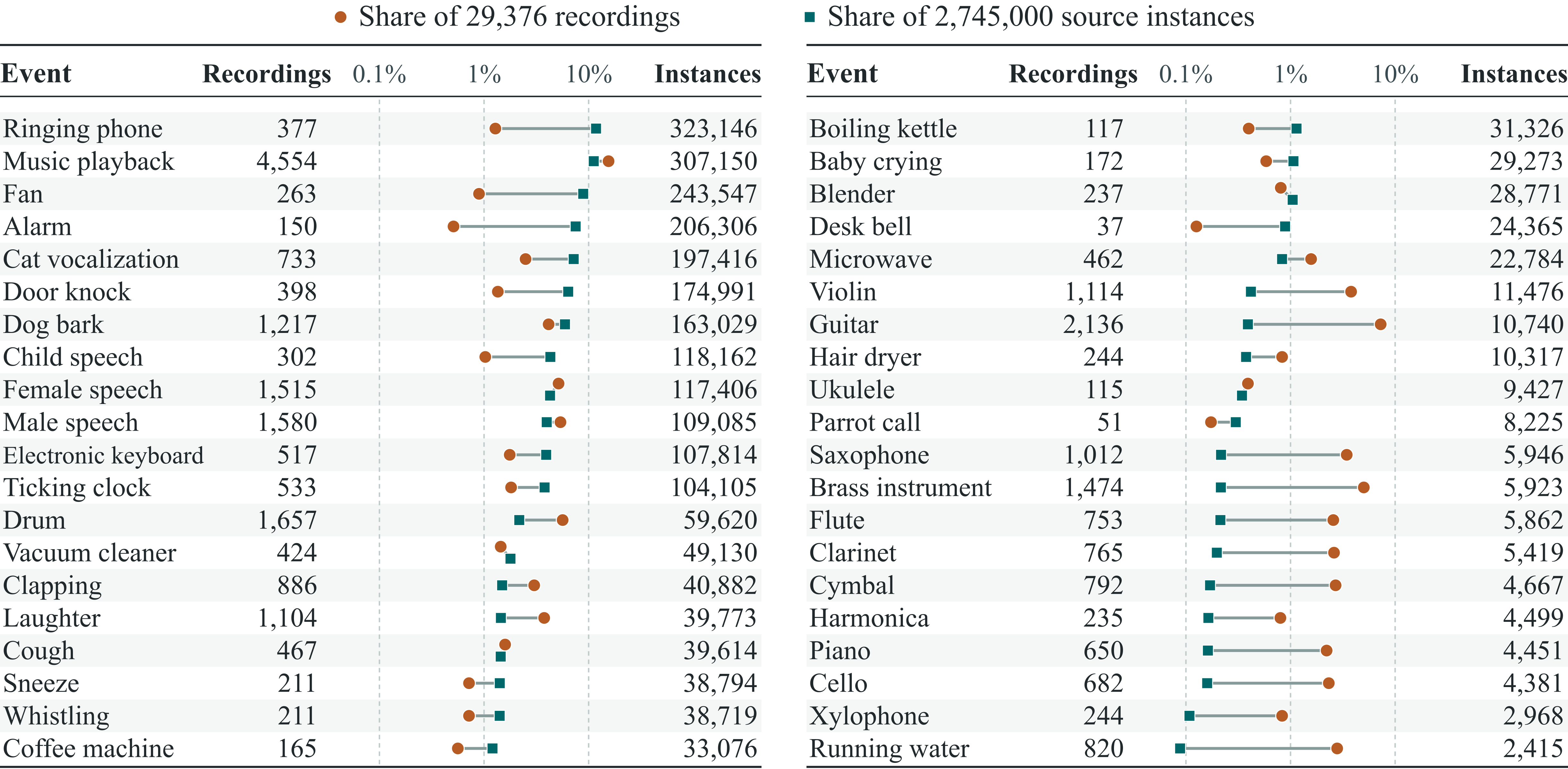}
\caption{\textbf{Recordings and source instances by event class.}
Percentage markers use a common logarithmic scale. Classes are ordered by the number of source instances.}
\label{fig:app_events}
\end{figure}

\clearpage
\subsection{Multi-Source Questions and Reference Answers}
\label{app:source_qa}

One mixture can yield several questions about its active sources (Table~\ref{tab:app_source_qa}).

\begin{table}[!htbp]
\centering
\caption{\textbf{Multi-source questions by task and split.}
Counts include all eligible questions before sampling.}
\label{tab:app_source_qa}
\small
\setlength{\tabcolsep}{4pt}
\begin{tabular*}{0.88\linewidth}{@{\extracolsep{\fill}}lrrr@{}}
\toprule
Task & Train & Dev & Test \\
\midrule
\multicolumn{4}{@{}l}{\textit{Benchmark tasks}} \\
All active sources & 1,080,000 & 3,600 & 14,400 \\
Direction $\to$ event & 753,208 & 2,477 & 10,069 \\
Event $\to$ direction & 808,858 & 2,696 & 10,766 \\
\addlinespace[2pt]
Furniture occlusion & 2,046 & 28 & 126 \\
Room localization & 1,728 & 12 & 270 \\
Pairwise direction & 797,471 & 2,664 & 10,612 \\
Proximity & 506,168 & 1,663 & 6,711 \\
\midrule
\multicolumn{4}{@{}l}{\textit{Auxiliary tasks}} \\
Distance to the agent & 670,341 & 2,213 & 8,794 \\
Angular proximity & 520,402 & 1,732 & 6,900 \\
Floor-plan region & 729,262 & 2,893 & 9,653 \\
Same room & 7,660 & 280 & 1,416 \\
Wall occlusion & 1,134 & 8 & 176 \\
\midrule
\textbf{Total} & \textbf{5,878,278} & \textbf{20,266} & \textbf{79,893} \\
\bottomrule
\end{tabular*}
\end{table}

\paragraph{Multi-source perception.}
We order the active sources by onset and retain repeated classes.
We separate successive \texttt{class|distance|direction} entries with
\texttt{<sc>}. Horizontal distance bins are $[0,1)$, $[1,2)$, $[2,3)$ and $[3,\infty)$ in meters.
We use eight $45^\circ$ sectors. The front sector is centered on the
agent's heading and azimuth increases to the left. We use Chinese labels for training
and English glosses in Table~\ref{tab:physhear_qa}.

\paragraph{Target-source perception.}
A cue must identify exactly one active source. If two phones ring
in different sectors, either direction identifies one phone, but
the event label alone cannot specify which phone to locate.

\paragraph{Spatial reasoning.}
Pairwise direction asks whether the second source lies to the left
or right when facing the first. Proximity asks which of two sources
is closer to a third in the horizontal plane. Furniture occlusion
requires an obstruction on the direct path to the receiver.

\paragraph{Room localization.}
We render the same recording in rooms A, B and C, changing only
the target RIR. The panorama, floor plan and other sounds remain
fixed (Fig.~\ref{fig:app_room_triplet}). Each question presents
one mixture.

\begin{figure}[!htbp]
\centering
\includegraphics[width=.94\linewidth]{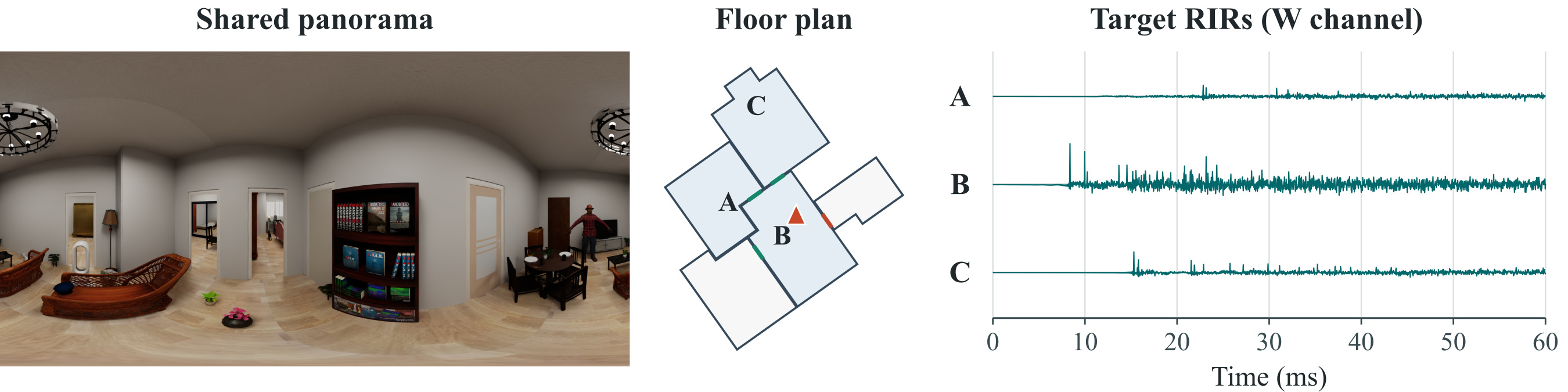}
\caption{\textbf{Which room is the dog barking in?}
The triangle marks the agent facing up. The traces show the first
60\,ms of the target RIR in each room on a common amplitude scale.}
\label{fig:app_room_triplet}
\end{figure}

\paragraph{Paired occlusion examples.}
We construct paired examples with and without direct-path
occlusion while keeping the target recording, panorama,
and other sounds fixed.

\clearpage
\subsection{Multi-Speaker Mixtures and Questions}
\label{app:speech_qa}

We reserve five of 20 meeting rooms from AcousticRooms~\cite{liu2025haae}
for testing (Fig.~\ref{fig:app_meeting_rooms}). Each room has ten material
configurations. For each configuration we sample 23 receiver positions in
training and development rooms and five in test rooms (Table~\ref{tab:app_speech_data}).

\begin{figure}[!htbp]
\centering
\includegraphics[width=\linewidth]{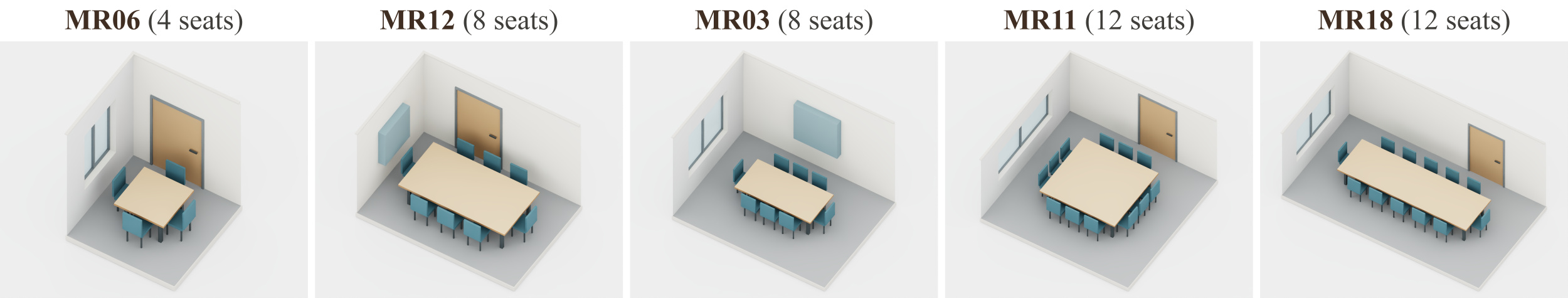}
\caption{\textbf{Meeting rooms in the test split.} The multi-speaker benchmark uses FOA audio only.}
\label{fig:app_meeting_rooms}
\end{figure}

\paragraph{Spatializing speech.}
We assign speakers to distinct seats, convolve their utterances with the
corresponding FOA RIRs and mix them at 16\,kHz using the prescribed offsets.
Training and development share 2,338 LibriSpeech speakers~\cite{panayotov2015librispeech}.
We spatialize LibriSpeechMix~\cite{kanda2020joint} for testing, using
2,620 \texttt{test-clean} utterances from 40 held-out speakers.

\begin{table}[!htbp]
\centering
\caption{\textbf{Multi-speaker data by split.} Positions are counted per configuration, paths per speaker and mixture.}
\label{tab:app_speech_data}
\footnotesize
\setlength{\tabcolsep}{3pt}
\begin{tabular*}{\linewidth}{@{\extracolsep{\fill}}lrrrr@{}}
\toprule
 & Train & Dev & Test & Total \\
\midrule
Meeting rooms & 13 & 2 & 5 & 20 \\
Material configurations across rooms & 130 & 20 & 50 & 200 \\
Receiver positions & 2,990 & 460 & 250 & 3,700 \\
\addlinespace[3pt]
One-speaker mixtures & 117,000 & 18,000 & 2,620 & 137,620 \\
Two-speaker mixtures & 208,000 & 32,000 & 2,620 & 242,620 \\
Three-speaker mixtures & 134,538 & 24,462 & 2,620 & 161,620 \\
All mixtures & 459,538 & 74,462 & 7,860 & \textbf{541,860} \\
Duration (hours) & 2,572.83 & 423.64 & 28.12 & 3,024.59 \\
\addlinespace[3pt]
Unobstructed paths & 711,827 & 118,093 & 11,947 & 841,867 \\
Occluded paths & 224,787 & 37,293 & 3,773 & 265,853 \\
\bottomrule
\end{tabular*}
\end{table}

Of the 7,860 test mixtures, 6,288 use a floor-based receiver and
1,572 use a tabletop receiver. All 3,773 occluded test paths occur
in the floor-based setting.

\paragraph{Multi-speaker perception.}
We order transcripts by onset and append a direction to each,
even when speakers share a sector. One reference reads
\texttt{he only shook his head <front-right> <sc> now that too is over <front>}.

\paragraph{Target-speaker perception.}
A three-second enrollment clip from another room contains a different
utterance by the target speaker. A direction can cue transcription
only when one speaker occupies that sector. A phrase of four to eight
consecutive words can cue localization only when it identifies one speaker.

\begin{table}[!htbp]
\centering
\caption{\textbf{Multi-speaker questions.}
Each enrollment query asks for a transcript and a direction (Table~\ref{tab:spatial_speech}).}
\label{tab:app_speech_qa}
\footnotesize
\setlength{\tabcolsep}{2.5pt}
\begin{tabular*}{\linewidth}{@{\extracolsep{\fill}}llrrrrrr@{}}
\toprule
 & & & & \multicolumn{4}{c}{Speakers per test mixture} \\
\cmidrule(l){5-8}
Query & Response & Train & Dev & One & Two & Three & Total \\
\midrule
All speakers & Transcripts and directions & 233,299 & 96 & 2,620 & 2,620 & 2,620 & 7,860 \\
Enrollment & Transcript and direction & 150,000 & 64 & --- & 2,620 & 2,620 & 5,240 \\
Direction & Transcript & 70,000 & 45 & --- & 1,871 & 2,570 & 4,441 \\
Phrase & Direction & 70,000 & 64 & --- & 2,619 & 2,620 & 5,239 \\
\midrule
\multicolumn{2}{@{}l}{\textbf{Total}} & 523,299 & 269 & 2,620 & 9,730 & 10,430 & \textbf{22,780} \\
\bottomrule
\end{tabular*}
\end{table}

The 523,299 training questions cover 233,299 mixtures
(Table~\ref{tab:app_speech_qa}). Varying the target yields 150,000
enrollment questions from 90,000 mixtures. We monitor training on
269 questions from 96 development mixtures.

\clearpage
\endgroup

%% file: sec/appendix_omni.tex
\clearpage
\section{Training \textsc{PhysHear-Omni}}
\label{app:omni}
\begingroup
\captionsetup{skip=4pt}
\setlength{\intextsep}{8pt plus 1pt minus 1pt}
\setlength{\textfloatsep}{10pt plus 1pt minus 1pt}

We train separate multi-source and multi-speaker models from
Qwen2.5-Omni-7B~\cite{xu2025qwen25omni}. Both follow the three-stage
schedule in Table~\ref{tab:app_training}.

\subsection{Far-Field Adaptation}
\label{app:far_field}

We first adapt the audio tower (AuT) to far-field mixtures through
supervised fine-tuning (SFT) on the 16\,kHz $W$ channel. Given the
mixture and a panorama, the multi-source model lists each event and
its distance bin in onset order. The multi-speaker model transcribes
all speakers or the speaker specified by an enrollment utterance.

We apply LoRA~\cite{hu2022lora} to the attention projections of AuT
and the language decoder ($r=32$, $\alpha=64$), and to the vision
encoder for multi-source QA ($r=16$, $\alpha=32$). We also train
the audio projection and the input and output embeddings of the
source separator \texttt{<sc>}.
For speech, we additionally train the speaker projection and
target-speaker activity head (Appendix~\ref{app:sft}).

\subsection{FOA Encoder Pretraining}
\label{app:foa_loss}

With AuT frozen, we train the FOA encoder to associate sounds with
their directions and activity using source annotations from PhysHear-Sim.

\paragraph{Spatial features.}
We use 96 mel bands at 24\,kHz for environmental sounds and 80 at
16\,kHz for speech. For each channel $c\in\{W,X,Y,Z\}$, we compute
the short-time Fourier transform with a 64\,ms Hann window and a
10\,ms hop. We denote the spectrum by $Z_c$ after scaling it by
$2/3$ at 24\,kHz or by 1 at 16\,kHz.
With mel filter bank $\mathcal M$, we compute power and normalized
intensity~\cite{politis2020seld} as
\begin{equation}
 P_c=\mathcal M(|Z_c|^2), \qquad
 I_d=\frac{2\mathcal M\!\left(\operatorname{Re}(Z_W^* Z_d)\right)}
 {\max\!\left(\sum_{c\in\{W,X,Y,Z\}}P_c,10^{-7}\right)},
 \qquad d\in\{X,Y,Z\}.
 \label{eq:app_intensity}
\end{equation}
We clip $(\log_{10}\max(P_c,10^{-9})+4)/3$ to $[-2,2]$ and stack
the four log-power features in $(W,X,Y,Z)$ order with $(I_X,I_Y,I_Z)$.

\paragraph{Local cross-attention.}
Three $3\times3$ convolutions with 32, 64, and 96 channels and
frequency--time strides $(2,1)$, $(2,2)$, and $(2,2)$ yield one
frame every 40\,ms. We project each frame to 384 dimensions.
FOA layers 2, 4, and 6 attend to AuT layers 11, 21, and 32,
respectively. We average adjacent AuT frames to match the 40\,ms
spacing and restrict attention to $\pm240$\,ms around each query.

\paragraph{Source activity.}
For each 200\,ms window, we average five spatial frames and predict
activity for each query. For each dry
environmental sound, we measure the maximum 20\,ms RMS level per
window relative to the clip peak for that source. Levels at or above
$-35$\,dB indicate activity and those below $-45$\,dB indicate silence.
For dry speech, we run WebRTC voice activity detection in modes 1 and 3
on 20\,ms frames. We label a window as active if both modes detect
speech for at least 50\% of its duration and inactive if both detect
silence for at least 90\%. We mask all other windows.

\paragraph{Source matching.}
A single-layer Transformer decoder uses $K=4$ queries for environmental
sounds and $K=3$ for speech. Following DETR~\cite{carion2020detr}, we pad
the reference set with empty entries and minimize the assignment cost
over all $K!$ permutations. Each query keeps the same assignment
throughout the clip.
The cost includes binary cross-entropy for presence and, for real
sources, twice the azimuth loss $1-\cos(\hat\theta-\theta)$. For
environmental sounds, we add the unweighted class cross-entropy and
$0.4$ times the masked activity loss. Speech activity enters the loss
only after matching.

\paragraph{Pretraining objective.}
Let $p_j$ be the probability that query $j$ represents a source.
Assuming independent Bernoulli trials, we obtain the probability of
$n$ sources from the coefficient of $z^n$,
\begin{equation}
 \Pr(N=n)=[z^n]\prod_{j=1}^{K}(1-p_j+p_jz),\qquad
 \mathcal L_{\mathrm{count}}=-\log\Pr(N=n_{\mathrm{ref}}).
 \label{eq:app_count}
\end{equation}
We combine presence, azimuth, count, activity, and classification losses as
\begin{equation}
 \mathcal L_{\mathrm{FOA}}=\mathcal L_{\mathrm{pres}}
 +2\mathcal L_{\mathrm{az}}+0.5\mathcal L_{\mathrm{count}}
 +\lambda_{\mathrm{act}}\mathcal L_{\mathrm{act}}
 +\lambda_{\mathrm{cls}}\mathcal L_{\mathrm{cls}} .
 \label{eq:app_foa_loss}
\end{equation}
We set $(\lambda_{\mathrm{act}},\lambda_{\mathrm{cls}})$ to $(0.4,1)$
for environmental sounds and $(0.2,0)$ for speech. Activity uses
binary cross-entropy over labeled windows. We weight the 40 event
classes by the inverse fourth root of their training frequencies,
normalize the mean weight over source instances to one, and clip
weights to $[0.5,2.5]$. At inference, the FOA Expert selects the
most probable nonzero count and keeps that many queries in descending
order of presence probability.

\subsection{Multimodal Supervised Fine-Tuning}
\label{app:sft}

We discard the source prediction decoder and add the pretrained FOA
encoder to the model from Appendix~\ref{app:far_field}. We concatenate
four consecutive spatial frames, apply layer normalization,
and project the resulting 1,536-dimensional vector to a single
3,584-dimensional spatial token. We zero-pad the last group if needed.

\paragraph{Multi-source QA.}
Each full 160\,ms interval contributes four audio tokens followed by a
spatial token. A 10\,s mixture yields 250 audio tokens and 63 spatial
tokens, with two audio tokens in the last interval. We prepend 288
visual tokens from the $672\times336$ panorama. For room localization,
the $336\times336$ floor plan adds 144 visual tokens.

\paragraph{Multi-speaker QA.}
We insert a speaker token immediately before each spatial token.
A frozen CAM++ encoder~\cite{wang2023campp} extracts features from the
mixture's $W$ channel. We pool these features over a 1\,s window
centered on each 160\,ms interval using the mean and standard deviation. For enrollment
questions, CAM++ encodes the entire 3\,s reference utterance into a
single embedding. The same projection maps the 512-dimensional mixture
and reference embeddings to speaker tokens. The reference token
precedes the mixture.

\paragraph{Answer and activity supervision.}
We average the cross-entropy over answer tokens for each question.
For enrollment questions, a linear head predicts target-speaker activity
from the decoder state at each mixture speaker token. We mark a full
160\,ms interval as active if at least two 20\,ms frames fall within
30\,dB of the target's peak frame power in the dry utterance. We add
the binary cross-entropy for this prediction with weight $0.2$.


\begin{table}[!htbp]
\centering
\caption{\textbf{Three-stage training schedule for PhysHear-Omni.}
We report global batch sizes, peak learning rates, and checkpoint
steps counted separately for each run. Paired entries correspond
to the original and far-field-adapted AuT, respectively.}
\label{tab:app_training}
\small
\setlength{\tabcolsep}{3pt}
\renewcommand{\arraystretch}{1.04}
\begin{tabular*}{\linewidth}{@{\extracolsep{\fill}}llcc@{}}
\toprule
Stage & Setting & Multi-source & Multi-speaker \\
\midrule
Far-field adaptation & Training examples & 1,080,000 & 383,299 \\
 & Batch size & 64 & 64 \\
 & Audio tower (LoRA) & $2\times10^{-5}$ & $2\times10^{-5}$ \\
 & Language decoder (LoRA) & $10^{-4}$ & $10^{-4}$ \\
 & Vision encoder (LoRA) & $10^{-5}$ & --- \\
 & Checkpoint step & 1 epoch & 1 epoch \\
\midrule
FOA encoder pretraining & Training mixtures & 1,080,000 & 455,691 \\
 & Batch size & 48 / 96 & 32 / 32 \\
 & Learning rate & $1.5\times10^{-4}$ / $5\times10^{-5}$ & $1.5\times10^{-4}$ / $5\times10^{-5}$ \\
 & Checkpoint step & 50k steps & 50k steps \\
\midrule
Multimodal SFT & Batch size & 64 & 64 \\
 & Spatial projection & $10^{-4}$ & $10^{-4}$ \\
 & Language decoder (LoRA) & $5\times10^{-5}$ & $5\times10^{-5}$ \\
 & FOA encoder & $10^{-5}$ & $10^{-5}$ \\
 & Checkpoint step & 1 epoch & 1 epoch \\
\bottomrule
\end{tabular*}
\end{table}

\paragraph{Optimization.}
We use AdamW with weight decay $0.01$ and clip the gradient norm
to 1. Both SFT stages use 3\% linear warmup followed by cosine
decay. The LoRA rates in Table~\ref{tab:app_training} apply to
factor $B$. Factor $A$ uses one eighth of this rate except during
multi-source far-field adaptation, where the rates are equal.
We use exponential moving averages of the FOA weights. For
multi-source QA, we select the checkpoint with the highest joint
class and azimuth F1 on the development set, using a $20^\circ$
tolerance and weighting the four source counts equally.

\endgroup

%% file: sec/appendix_experiments.tex
\section{Additional Experiments and Analysis}
\label{app:experiments}
\begingroup
\captionsetup{skip=4pt}
\setlength{\intextsep}{7pt plus 1pt minus 1pt}
\setlength{\textfloatsep}{9pt plus 1pt minus 1pt}
\setlength{\floatsep}{7pt plus 1pt minus 1pt}

\subsection{Additional Quantitative Results}
\label{app:localization}

\paragraph{Effect of source count.}
As the number of environmental sources rises from one to four,
class F1 falls from 87.87\% to 80.34\%, while class--direction F1
falls from 80.60\% to 67.04\% (Table~\ref{tab:app_by_count}).
With two and three speakers, direction-based transcription WER is
16.75\% and 31.92\%, respectively. Phrase-based localization accuracy
remains above 82\% in both groups.

\begin{table}[!htbp]
\centering
\caption{\textbf{PhysHear-Omni by source count (\%).}
In the lower panel, Dir.\ scores directions independently of words for
all-speaker questions, and Paired dir.\ first matches transcripts.}
\label{tab:app_by_count}
\small
\setlength{\tabcolsep}{2pt}
\begin{tabular*}{\linewidth}{@{\extracolsep{\fill}}lrrrr@{}}
\toprule
Sources & Class F1 & Count acc. & Class--direction F1 & Class--distance F1 \\
\midrule
1 & 87.87 & 98.00 & 80.60 & 69.60 \\
2 & 84.11 & 87.80 & 74.41 & 65.44 \\
3 & 82.06 & 75.00 & 69.74 & 66.06 \\
4 & 80.34 & 81.20 & 67.04 & 65.83 \\
\bottomrule
\end{tabular*}
\par\smallskip
\begin{tabular*}{\linewidth}{@{\extracolsep{\fill}}lrrrrrrrr@{}}
\toprule
 & \multicolumn{4}{c}{All speakers} & \multicolumn{2}{c}{Enrollment}
 & \multicolumn{1}{c}{Direction} & \multicolumn{1}{c@{}}{Phrase} \\
\cmidrule(lr){2-5}\cmidrule(lr){6-7}\cmidrule(lr){8-8}\cmidrule(l){9-9}
Speakers & WER & Count acc. & Dir. & Paired dir. & WER & Dir. & WER & Dir. \\
\midrule
1 & 2.39 & 99.92 & 82.94 & 82.94 & --- & --- & --- & --- \\
2 & 12.75 & 99.47 & 85.19 & 84.33 & 14.57 & 82.60 & 16.75 & 82.67 \\
3 & 21.32 & 93.40 & 83.79 & 81.30 & 27.88 & 80.15 & 31.92 & 82.25 \\
\bottomrule
\end{tabular*}
\end{table}

\paragraph{Associating transcripts with directions.}
To check whether each utterance is assigned to the right direction,
we first match transcripts by minimizing total word edit distance
without using directions. We then score directions, counting missing,
empty, or ambiguously matched transcripts as misses.
Direction accuracy falls from 83.97\% to 82.86\% under this criterion.
The gap is largest with three speakers (83.79\% vs.\ 81.30\%).
Figure~\ref{fig:app_speech_case} illustrates this error.

\paragraph{Acoustic rendering.}
For Table~\ref{tab:physhear_speech_ablations}a, we train identical
localizers for 50,000 steps using geometric acoustics (GA) or hybrid
wave--geometric simulation. We render every test mixture both ways,
keeping the speech signals, onsets, source positions, and receiver
pose fixed. We pool one-to-one matches within $20^\circ$ to compute
localization F1. On hybrid mixtures, hybrid training raises recall from
50.91\% to 66.60\% on 3,773 occluded paths and from 90.22\% to 92.02\%
on 11,947 unobstructed paths. On GA mixtures, the GA-trained model
achieves higher localization F1 (79.76\% vs.\ 76.15\%).

\paragraph{AuT features.}
The separate comparison in Table~\ref{tab:physhear_speech_ablations}b
uses activity supervision on hybrid mixtures. The standalone encoder
has nine self-attention layers. The fusion encoder has six self-attention
layers and three local cross-attention blocks. After 50,000 steps with
global batch sizes of 16 and 32, respectively, they reach 90.10\% and
92.03\% localization F1. The fusion model with the adapted
AuT yields 92.45\%.

\subsection{Multi-View Source Association}
\label{app:views}

\paragraph{Observations.}
We render the same mixture at four positions about 1\,m apart,
keeping the sources and the agent's heading fixed
(Fig.~\ref{fig:app_multiview}).
PhysHear-Omni processes the FOA audio
and panorama at each position independently.
We add views along the path and score all predictions relative
to the first pose (Table~\ref{tab:physhear_views}).

\paragraph{Matching and fusion.}
The model may list the same sounds in different orders across views.
We use the agent's poses to map predicted source locations into a
common frame and select an anchor view with the most frequently
predicted source count. Hungarian matching pairs predictions from
each view with those in the anchor based on location, event class,
and relative output rank. For each source, we use confidence-weighted
voting for the class and combine direction and distance estimates
on a shared grid. The baseline changes only the matching step,
pairing predictions by output order (Table~\ref{tab:app_views}).

\begin{figure}[!t]
\centering


\includegraphics[width=\linewidth]{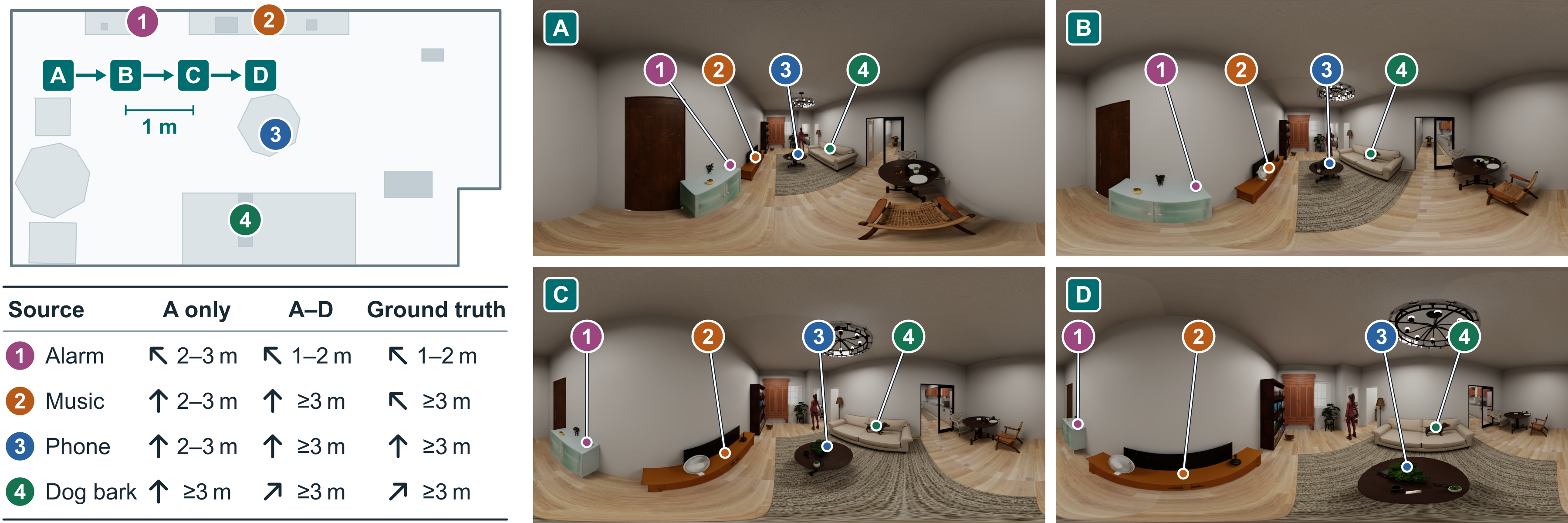}
\caption{\textbf{Single-view and four-view localization.}
A--D mark the agent's positions. Numbers identify the same sources
across views. Directions and distances are relative to A
($\uparrow$ denotes front). Fusing all four views corrects the
dog's direction from front to front-right and the alarm's distance
from 2--3\,m to 1--2\,m.}
\label{fig:app_multiview}

\par\medskip


\begin{minipage}{\linewidth}
\centering
\captionof{table}{\textbf{F1 gains from additional views and
source matching.}
Brackets show 95\% confidence intervals from paired bootstrap
resampling over test homes. F1 scores range from 0 to 100.}
\label{tab:app_views}

\small
\setlength{\tabcolsep}{3pt}

\begin{tabular*}{\linewidth}{@{\extracolsep{\fill}}lrrr@{}}
\toprule
Comparison & Class & Class--direction & Class--distance \\
\midrule
Four views vs.\ one (Hungarian)
& $+4.06\ [1.90,6.67]$
& $+9.42\ [5.82,13.21]$
& $+6.12\ [0.24,12.09]$ \\

Hungarian vs.\ output order (four views)
& $+1.29\ [0.64,1.92]$
& $+2.54\ [1.80,3.29]$
& $+2.07\ [1.01,3.09]$ \\
\bottomrule
\end{tabular*}
\end{minipage}

\par\medskip


\begin{minipage}{\linewidth}
\centering
\captionof{table}{\textbf{Mapping synthetic events to STARSS23.}
The eight evaluation classes cover 23 synthetic labels.
A clip may contain several classes or multiple tracks of
the same class.}
\label{tab:app_real_map}

\small
\setlength{\tabcolsep}{5pt}
\renewcommand{\arraystretch}{1.02}

\begin{tabularx}{\linewidth}{@{}lXrr@{}}
\toprule
Evaluation class & Corresponding synthetic labels & Clips & Tracks \\
\midrule
Male speech
& Male speech & 381 & 561 \\

Female speech
& Female speech & 242 & 292 \\

Music
& Music playback & 81 & 81 \\

Musical instrument
& Brass instrument, cello, clarinet, cymbal, drum,
electronic keyboard, flute, guitar, harmonica, piano,
saxophone, ukulele, violin, xylophone & 55 & 55 \\

Laughter
& Laughter & 50 & 54 \\

Domestic sounds
& Fan, kettle, vacuum cleaner & 37 & 37 \\

Water tap
& Running water & 20 & 20 \\

Bell
& Desk bell & 10 & 10 \\

\midrule
Total & Distinct clips and source tracks & 527 & 1,110 \\
\bottomrule
\end{tabularx}
\end{minipage}

\end{figure}

\newpage

\subsection{Sim-to-Real Transfer on STARSS23}
\label{app:real}

We train all FOA Experts in Table~\ref{tab:physhear_real_transfer}
exclusively on synthetic mixtures rendered with GA or hybrid
wave--geometric simulation. We evaluate them on the same eight-class
subset of STARSS23 without fine-tuning on real recordings.

Table~\ref{tab:app_real_map} shows how 23 of the 40 synthetic event
labels map to the eight evaluation classes. We apply this mapping
at inference for the 40-class experts ($40\!\to\!8$). For direct
8-class training, we use aggregate statistics from the STARSS23
\texttt{dev-train} annotations to guide mixture generation.

\subsection{Qualitative Examples and Failure Cases}
\label{app:qualitative}

\paragraph{Room localization.}
In Fig.~\ref{fig:physhear_qualitative}(b), the panorama and floor
plan remain fixed, so only acoustic cues distinguish the three
renderings. Qwen3.8-Omni-Flash selects the receiver's room in all
three cases. PhysHear-Omni correctly determines whether
the bark comes from the receiver's room but struggles to distinguish
between the two neighboring rooms.

\paragraph{Speaker attribution.}
In Fig.~\ref{fig:app_speech_case}, PhysHear-Omni correctly
transcribes speaker A's utterance given an enrollment recording.
When given A's direction alone, it also includes speaker B's words.
The all-speaker response reveals the attribution error more clearly.
The model transcribes every word correctly and identifies both
directions, yet assigns both utterances to the speaker in front
and leaves the front-right transcript empty.

\begin{figure}[!htbp]
\centering
\includegraphics[width=.96\linewidth]{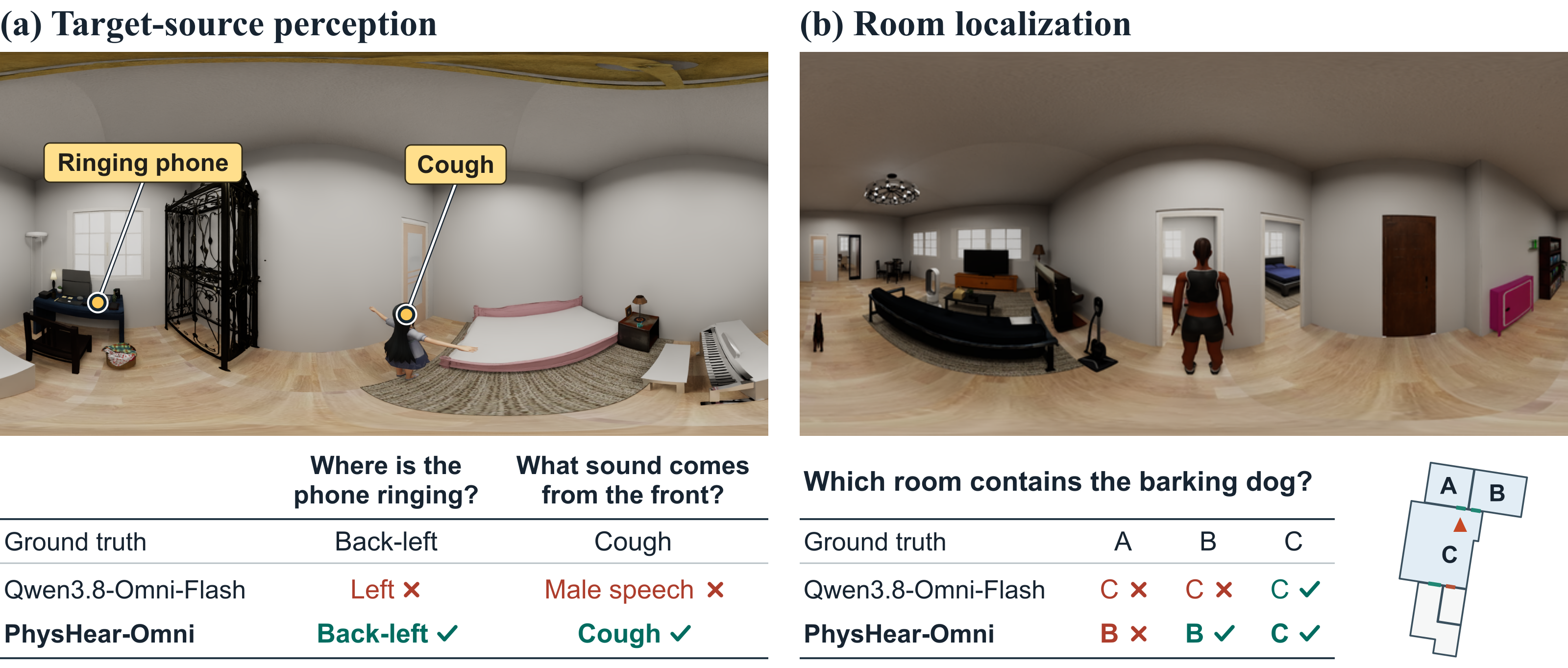}
\caption{\textbf{Target-source perception and room localization.}
(a) Yellow markers indicate the two active sources.
(b) We render the same bark in rooms A, B, and C by changing only
its RIR. The piano, panorama, and floor plan remain fixed.
We shorten the prompts and standardize answer labels for display.}
\label{fig:physhear_qualitative}
\end{figure}

\begin{figure}[!htbp]
\centering
\includegraphics[width=.96\linewidth]{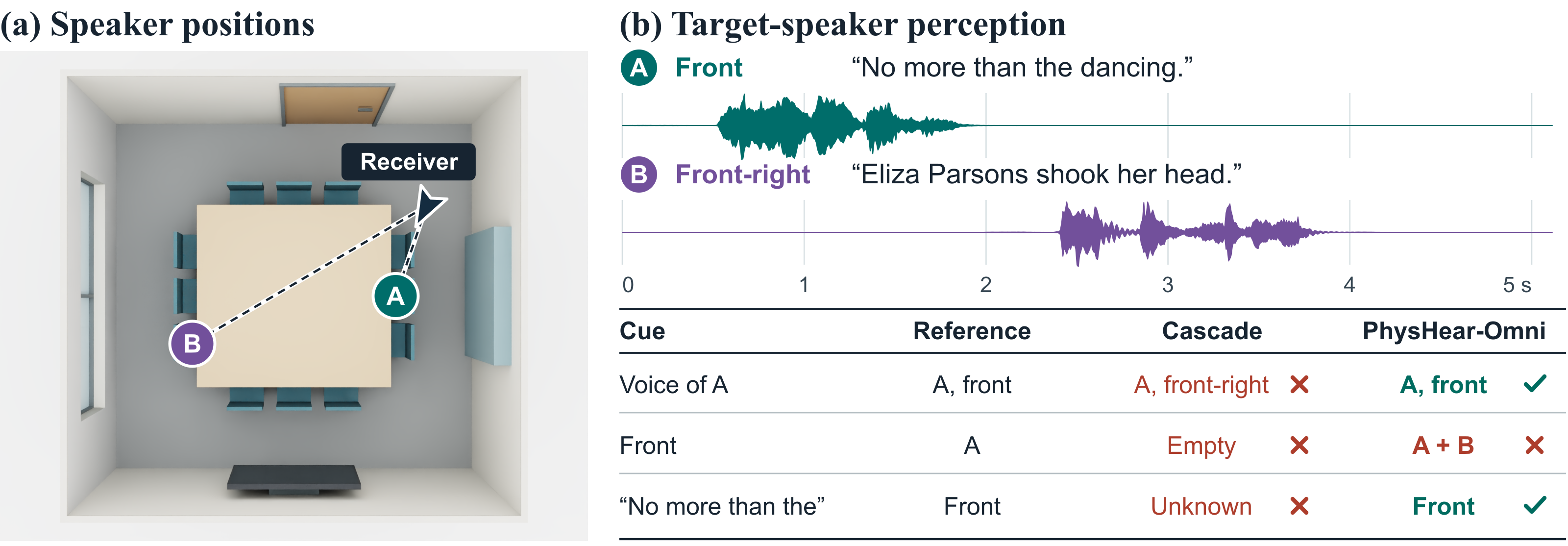}
\caption{\textbf{Target-speaker perception in a two-speaker mixture.}
(a) The arrow indicates the receiver's heading. The room view is for
illustration only. (b) The waveforms show each speaker's contribution
to the $W$ channel, normalized separately. In the answers, A and B
denote the corresponding transcripts and $A+B$ their concatenation.}
\label{fig:app_speech_case}
\end{figure}